\PassOptionsToPackage{unicode}{hyperref}
\PassOptionsToPackage{hyphens}{url}
\PassOptionsToPackage{dvipsnames,svgnames,x11names}{xcolor}
\documentclass[
  11pt,
]{article}
\usepackage{xcolor}
\usepackage[a4paper,margin=2.5cm]{geometry}
\usepackage{amsmath,amssymb}
\usepackage{iftex}
\ifPDFTeX
  \usepackage[T1]{fontenc}
  \usepackage[utf8]{inputenc}
  \usepackage{textcomp} 
\else 
  \usepackage{unicode-math} 
  \defaultfontfeatures{Scale=MatchLowercase}
  \defaultfontfeatures[\rmfamily]{Ligatures=TeX,Scale=1}
\fi
\usepackage{lmodern}
\ifPDFTeX\else
\fi
\IfFileExists{upquote.sty}{\usepackage{upquote}}{}
\IfFileExists{microtype.sty}{
  \usepackage[]{microtype}
  \UseMicrotypeSet[protrusion]{basicmath} 
}{}
\usepackage{setspace}
\makeatletter
\@ifundefined{KOMAClassName}{
  \IfFileExists{parskip.sty}{%
    \usepackage{parskip}
  }{
    \setlength{\parindent}{0pt}
    \setlength{\parskip}{6pt plus 2pt minus 1pt}}
}{
  \KOMAoptions{parskip=half}}
\makeatother
\usepackage{longtable,booktabs,array}
\usepackage{calc} 
\usepackage{etoolbox}
\makeatletter
\patchcmd\longtable{\par}{\if@noskipsec\mbox{}\fi\par}{}{}
\makeatother
\IfFileExists{footnotehyper.sty}{\usepackage{footnotehyper}}{\usepackage{footnote}}
\makesavenoteenv{longtable}
\usepackage{graphicx}
\makeatletter
\newsavebox\pandoc@box
\newcommand*\pandocbounded[1]{
  \sbox\pandoc@box{#1}%
  \Gscale@div\@tempa{\textheight}{\dimexpr\ht\pandoc@box+\dp\pandoc@box\relax}%
  \Gscale@div\@tempb{\linewidth}{\wd\pandoc@box}%
  \ifdim\@tempb\p@<\@tempa\p@\let\@tempa\@tempb\fi
  \ifdim\@tempa\p@<\p@\scalebox{\@tempa}{\usebox\pandoc@box}%
  \else\usebox{\pandoc@box}%
  \fi%
}
\def\fps@figure{htbp}
\makeatother
\usepackage[numbers,square,sort&compress]{natbib}
\usepackage[T1]{fontenc}
\usepackage{newtxtext,newtxmath}
\usepackage{newunicodechar}
\newunicodechar{≥}{\ensuremath{\geq}}
\newunicodechar{×}{\ensuremath{\times}}
\newunicodechar{π}{\ensuremath{\pi}}
\newunicodechar{−}{\ensuremath{-}}
\newunicodechar{…}{\ldots}
\newunicodechar{′}{\ensuremath{'}}
\newunicodechar{‐}{-}
\newunicodechar{²}{\textsuperscript{2}}
\usepackage{caption}
\usepackage{xurl}
\usepackage{etoolbox}
\AtBeginEnvironment{longtable}{\small}
\usepackage{bookmark}
\IfFileExists{xurl.sty}{\usepackage{xurl}}{} 
\hypersetup{
  pdftitle={From general-purpose software to laboratory-specific methods: coding-agent-assisted animal tracking},
  pdfauthor={Nikolaus Correll, Department of Aerospace and Mechanical Engineering, University of Notre Dame},
  colorlinks=true,
  linkcolor={black},
  filecolor={Maroon},
  citecolor={black},
  urlcolor={blue},
  pdfcreator={LaTeX via pandoc}}

\title{From general-purpose software to laboratory-specific methods:
coding-agent-assisted animal tracking}
\author{Nikolaus Correll, Department of Aerospace and Mechanical
Engineering, University of Notre Dame}
\date{}

\begin{document}
\maketitle
\begin{abstract}
Animal tracking in video is central to behavioural research, but setups
differ between laboratories, and general-purpose trackers either fail on
some or accumulate options until they are hard to maintain. We propose a
different model for research software: lean, tested building blocks that
a coding agent installs, assembles and extends for each user's data. A
researcher-directed coding agent modernised SwisTrack, a 2004 tracker,
adding multi-object tracking, identity recovery, a label-free identity
network and 3D tracking. On annotated zebrafish videos used in
development, SwisTrack exceeded idTracker and idtracker.ai in identity
accuracy on two of three sequences and came within 0.004 on the third.
On a public benchmark of flies, mice and zebrafish, its motion tracker
ran faster than real time on a laptop; with offline contrastive identity
learning, added after this benchmark exposed failures with fish, its
median identity accuracy, also on unseen segments, came within 0.002 of
idtracker.ai's and exceeded TRex's for each species. In the wild, it
kept identities better than two popular trackers but detected fewer
animals; where a moving camera defeated it, researcher and agent
narrowed the gap. Users adopt it by pasting the repository's address
into their coding agent; maintainers could focus on tests and
benchmarks.
\end{abstract}

\setstretch{1.1}

\section{Introduction}\label{introduction}

Automated tracking of animals in video has transformed behavioural
research, from the movement of single insects to the collective
behaviour of fish schools and the social interactions of mice
\citep{Dell2014, Pereira2020}. The tools that make this possible range
from classical background subtraction and blob tracking
\citep{Branson2009, Correll2006, Lochmatter2008, Rodriguez2018} to
appearance-based identification of individuals
\citep{PerezEscudero2014, RomeroFerrero2019, Walter2021, Torrents2026},
fiducial markers \citep{Mersch2013} and deep-learning pose estimation
\citep{Mathis2018, Pereira2022}.

Two problems persist. The first is technical: identities. When animals
touch or cross, trackers that rely on motion swap their identities, and
each swap persists for the rest of the video. Tools that recognise
individuals by appearance avoid this, but they learn the appearance from
the whole video before assigning identities, which requires substantial
computation and precludes live tracking
\citep{PerezEscudero2014, RomeroFerrero2019, Torrents2026}. TRex
combines real-time tracking with an optional identification network
\citep{Walter2021}, and generic multi-object trackers from computer
vision rely on motion or on appearance models trained on labelled
pedestrians \citep{Bewley2016, Wojke2017, Zhang2022, Cao2023}, which
rarely exist for animals \citep{Zhang2023AT}.

The second problem is about software. Every experiment is different: the
species, arena, lighting, camera, number of animals and the scientific
question. A tool that is to work for everyone must offer an option for
every situation, and research tools accordingly accumulate configuration
options, plug-ins and dependencies. Software in use grows in complexity
unless effort is spent to reduce it \citep{Lehman1980}, and in system
software, up to about half of the configuration options were rarely set
by users \citep{Xu2015}. Research software is mostly developed by small
teams of students and postdocs without long-term funding for maintenance
\citep{Siepel2019, Carver2022}. Of 98 omics tools tested, 28\% could not
be installed \citep{Mangul2019}, and 74\% of R scripts in a public
repository failed to run \citep{Trisovic2022}. Animal tracking is no
exception: a comparison of 28 free trackers documented large differences
in installation and usability \citep{Panadeiro2021}. Best practices
\citep{Wilson2014} and packaging \citep{Gruning2018} help, but depend on
scarce human effort. Users without programming experience are left with
tools that almost fit their problem.

Large language models can now write, debug and test code
\citep{Chen2021}, and coding agents operate a computer to build
software, run experiments and fix errors \citep{Yang2024, Wang2025}.
Agents resolved 2\% of real GitHub issues in 2023 \citep{Jimenez2024},
and the length of tasks they complete with 50\% success doubles about
every seven months \citep{Kwa2025}. Agents can install repositories from
their documentation, although not yet reliably
\citep{Eliseeva2025, Bouzenia2025}. In science, agents have planned and
executed chemistry experiments \citep{Boiko2023} and composed existing
tools into analysis pipelines \citep{Swanson2025}, and research code has
been packaged as tools for agents \citep{Miao2025, Gao2025}. The idea
that users should tailor software to their needs is old
\citep{Ko2011, Shirky2004}; language models may make it practical
\citep{Litt2025}. We argue that this changes the economics of research
software. Instead of one general tool with many options, a project can
provide a lean set of well-tested building blocks, benchmarks to measure
success, and instructions for coding agents. Each user's agent installs
the software, assembles and tunes a pipeline for the user's data, writes
new components when needed, and contributes useful ones back (Figure 1).

\begin{figure}
\centering
\includegraphics[width=1\linewidth,height=\textheight,keepaspectratio,alt={Research software adapted by coding agents. (a) SwisTrack's building blocks, combined into pipelines that run headless or in the graphical interface; dark: stages added or rewritten with the coding agent. Tools for synthetic ground truth, evaluation, identity correction and 3D tracking, unit tests, continuous integration and benchmarks check every change. (b) The workflow: the user gives a coding agent sample videos and a description of the problem; the agent, guided by the repository's instructions, builds and tests the software, assembles and tunes a pipeline, measures its accuracy, writes new components when needed, and contributes them back as pull requests. (c) Example pipelines (frames of the project's overview video): ten cockroaches with identities kept, 30 objects in a synthetic benchmark video, synthetic AprilTag markers, and pedestrians with a YOLOX detector.}]{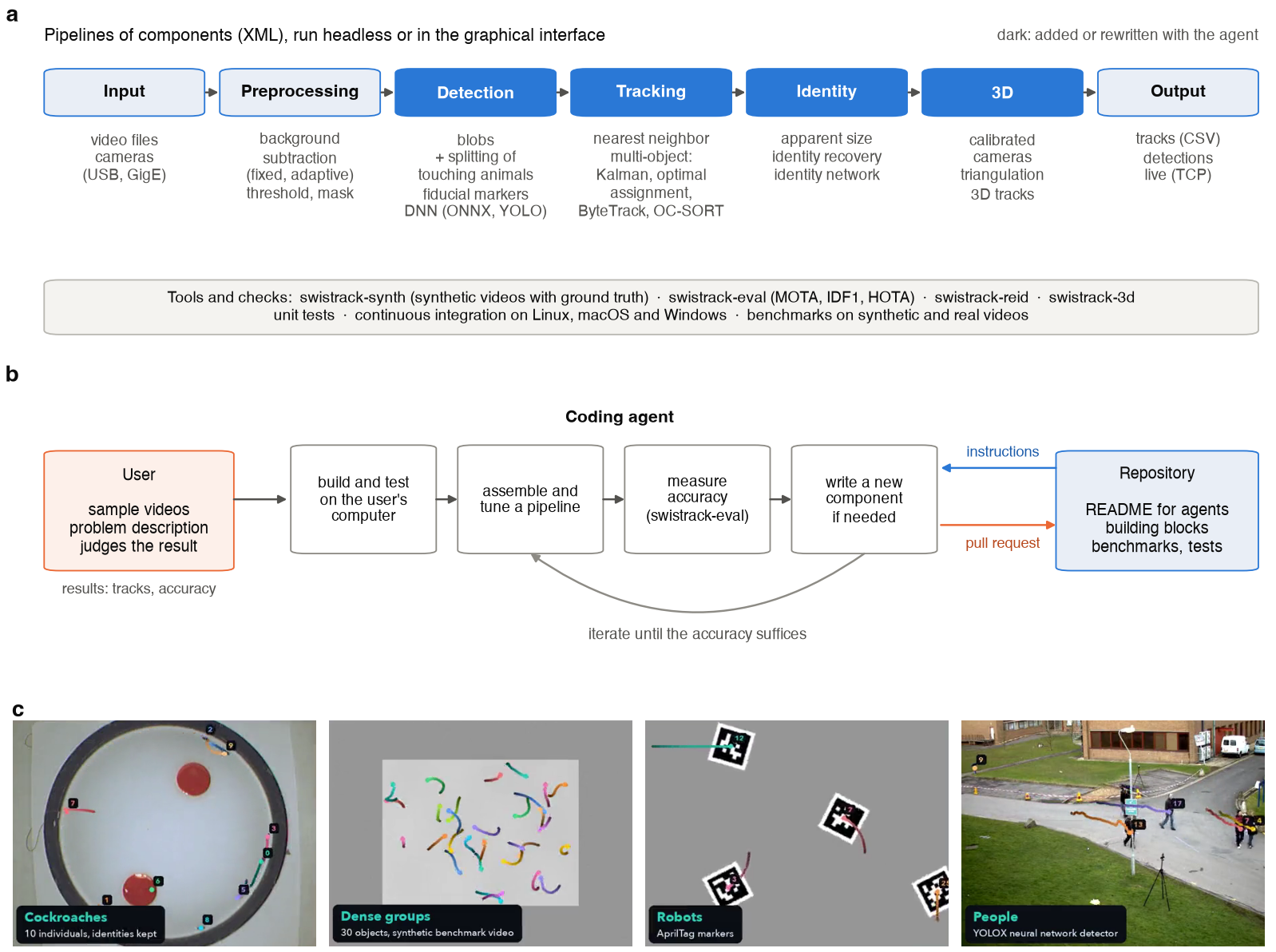}
\caption{\textbf{Research software adapted by coding agents.} (a)
SwisTrack's building blocks, combined into pipelines that run headless
or in the graphical interface; dark: stages added or rewritten with the
coding agent. Tools for synthetic ground truth, evaluation, identity
correction and 3D tracking, unit tests, continuous integration and
benchmarks check every change. (b) The workflow: the user gives a coding
agent sample videos and a description of the problem; the agent, guided
by the repository's instructions, builds and tests the software,
assembles and tunes a pipeline, measures its accuracy, writes new
components when needed, and contributes them back as pull requests. (c)
Example pipelines (frames of the project's overview video): ten
cockroaches with identities kept, 30 objects in a synthetic benchmark
video, synthetic AprilTag markers, and pedestrians with a YOLOX
detector.}
\end{figure}

We illustrate this model with SwisTrack, a tracking system first
developed in 2004 \citep{Correll2006, Lochmatter2008} whose code, last
ported in 2022, no longer compiled with current compilers and libraries.
Directed by short requests from a researcher, a coding agent modernised
its build for Linux, macOS and Windows, implemented a modern
multi-object tracker, identity recovery, a label-free identity network
and multi-camera 3D tracking, and benchmarked them against established
tools on synthetic and real videos. Here we describe the resulting
system, its performance, and the development process, and discuss the
opportunities and risks of agent-adapted research software.

\section{Results}\label{results}

\subsection{Building blocks and the agent
workflow}\label{building-blocks-and-the-agent-workflow}

SwisTrack processes video in a pipeline of components (Figure 1a):
inputs (video files, cameras), preprocessing (background subtraction
with a fixed or adaptive model, thresholding, masks), detection (blobs,
fiducial markers, or deep-learning detectors in the ONNX format),
tracking, calibration and output. Pipelines are XML files that run
headless (\texttt{SwisTrack-batch}) or in a graphical interface that
shows the intermediate images of every component. Algorithms are
implemented as C++ classes without user-interface dependencies, each
with unit tests, and evaluation tools compute standard multi-object
tracking metrics (CLEAR MOT, IDF1 and HOTA; Methods) against ground
truth.

The project README is written for two readers. Users need no
installation instructions: they paste the repository's address into a
coding agent and ask it to build SwisTrack (``Clone
https://github.com/correlllab/swistrack and build it on this computer.
Follow the instructions for coding agents at the end of its README.''),
then give it sample videos, describe their problem, and ask it to share
new solutions as pull requests. Agents find build instructions for each
operating system, the pipeline format, a table of building blocks, a
decision guide for choosing among them, instructions for measuring
accuracy with or without ground truth, and conventions for extending and
contributing (Figure 1b).

\subsection{A modern multi-object
tracker}\label{a-modern-multi-object-tracker}

The new tracking component combines current practice in multi-object
tracking \citep{Bewley2016, Zhang2022, Cao2023}: a constant-velocity
Kalman filter per animal, optimal assignment of detections to tracks
with Mahalanobis gating, association that also uses low-confidence
detections to bridge partial occlusions \citep{Zhang2022}, and
observation-centric recovery after occlusions \citep{Cao2023} (Methods).
When the number of animals is known, lost animals are re-identified
rather than given new identities. A blob detector learns the size of a
single animal and splits blobs of touching animals with a
shape-constrained Gaussian mixture.

On synthetic videos with exact ground truth (Figure 2; five scenarios
with 8 to 30 animals, three random seeds), the new tracker, with blob
splitting and a known number of animals, raised identity accuracy (IDF1)
from 0.46--0.76 for the classic nearest-neighbour tracker to 0.91--0.98,
and reduced identity switches from 15--107 to 0--7 per 600 frames. On a
recorded video of ten cockroaches that frequently huddle (900 frames),
the classic pipeline produced 48 track fragments; the new pipeline kept
ten tracks in 99.0\% of the frames and used exactly ten identities.

\begin{figure}
\centering
\includegraphics[width=1\linewidth,height=\textheight,keepaspectratio,alt={Tracking accuracy on synthetic and recorded videos. (a) Identity accuracy (IDF1) and (b) identity switches per 600 frames of the classic nearest-neighbour tracker, the multi-object tracker, and the multi-object tracker with blob splitting and a known number of objects, in five synthetic scenarios (means of three seeds). (c) Recorded video of ten cockroaches (frames of the project's overview video): track identities created by the classic tracker (48) and by the multi-object tracker with a known number of animals (10).}]{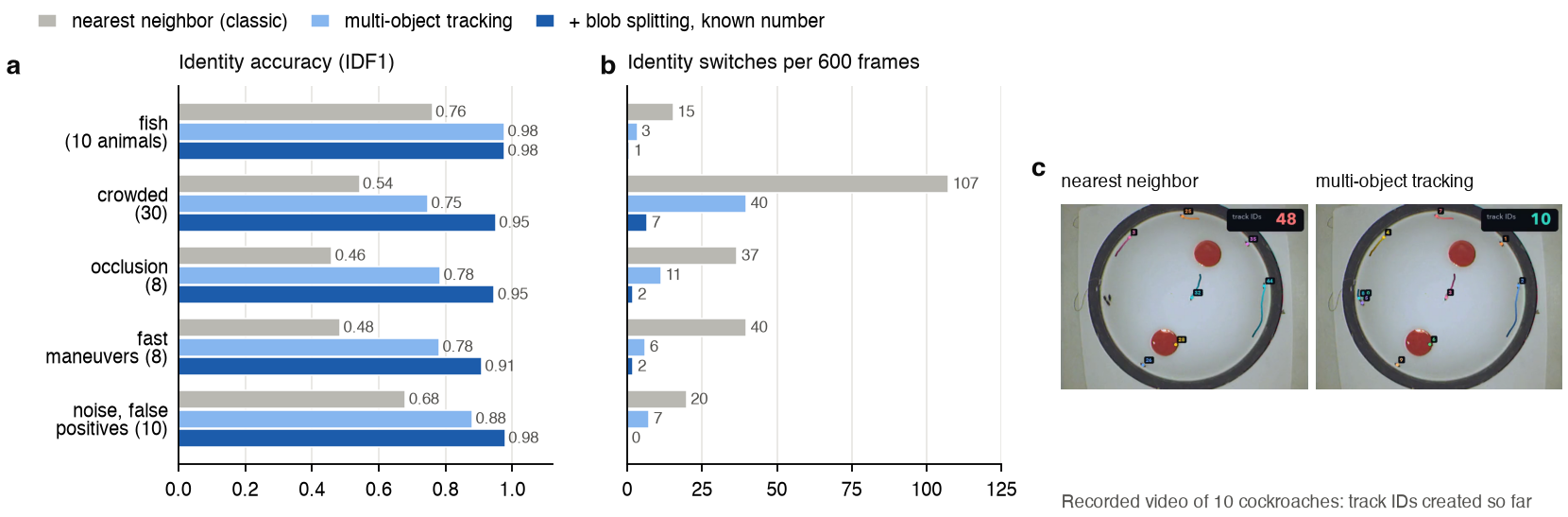}
\caption{\textbf{Tracking accuracy on synthetic and recorded videos.}
(a) Identity accuracy (IDF1) and (b) identity switches per 600 frames of
the classic nearest-neighbour tracker, the multi-object tracker, and the
multi-object tracker with blob splitting and a known number of objects,
in five synthetic scenarios (means of three seeds). (c) Recorded video
of ten cockroaches (frames of the project's overview video): track
identities created by the classic tracker (48) and by the multi-object
tracker with a known number of animals (10).}
\end{figure}

\subsection{Identities in real videos}\label{identities-in-real-videos}

We evaluated identity tracking on the 3D-ZeF benchmark
\citep{Pedersen2020}, videos of two or five zebrafish filmed from the
top and the front at 60 frames per second with manually annotated
identities (Figure 3). We compared SwisTrack with the original idTracker
\citep{PerezEscudero2014}, run under GNU Octave, and idtracker.ai 6
\citep{Torrents2026}, using comparable segmentation for all trackers.

\begin{figure}
\centering
\includegraphics[width=1\linewidth,height=\textheight,keepaspectratio,alt={Identity accuracy and speed on 3D-ZeF. (a) ZebraFish-04: top view with SwisTrack tracks (top view, size cue and identity recovery; last 1.5 s), and the front view used for 3D tracking. (b) IDF1 of SwisTrack variants (blue; each adds to the previous, and 3D adds the front camera to the top view with the size cue), idTracker and idtracker.ai on the four sequences (--: not run). (c) Processing time per sequence on an Apple M4 Pro laptop without CUDA GPU (log scale). SwisTrack: top view with size cue, including start-up.}]{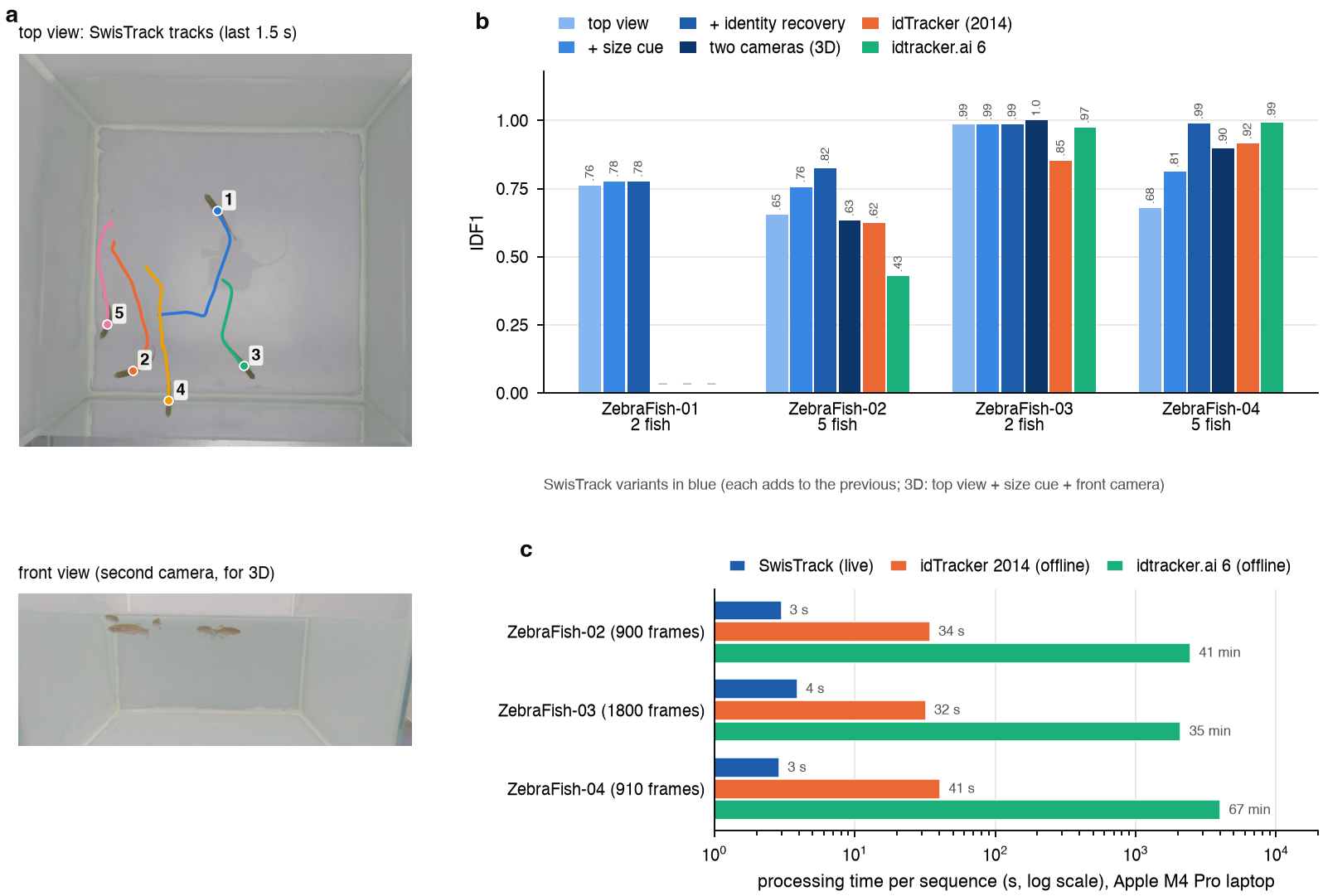}
\caption{\textbf{Identity accuracy and speed on 3D-ZeF.} (a)
ZebraFish-04: top view with SwisTrack tracks (top view, size cue and
identity recovery; last 1.5 s), and the front view used for 3D tracking.
(b) IDF1 of SwisTrack variants (blue; each adds to the previous, and 3D
adds the front camera to the top view with the size cue), idTracker and
idtracker.ai on the four sequences (--: not run). (c) Processing time
per sequence on an Apple M4 Pro laptop without CUDA GPU (log scale).
SwisTrack: top view with size cue, including start-up.}
\end{figure}

With the top view alone, SwisTrack reached IDF1 0.65--0.99. Two
additions improved this. First, for a single top-down camera, the
tracker filters each animal's apparent size, which depends on its
distance from the camera and on the individual; penalising
size-inconsistent associations raised IDF1 on the five-fish sequences
from 0.65 to 0.76 and from 0.68 to 0.81. Second, combining the top and
front cameras in 3D, with cross-view matching guided by the tracks'
predictions, reached 1.00 on ZebraFish-03, but 0.90 on ZebraFish-04 and
0.63 on ZebraFish-02.

\subsection{Identity recovery}\label{identity-recovery}

An analysis of the remaining errors on ZebraFish-04 (Figure 4a) showed
that SwisTrack made few identity swaps (four in 910 frames), but each
persisted, so that four swaps cost a third of the identity accuracy.
idtracker.ai made a similar number of swaps at the same encounters but
corrected each within 6--24 frames, because it recognises the fish by
their appearance. The swaps occurred when two fish touched and the
segmentation produced one large blob and a small fragment, such as a
tail.

\begin{figure}
\centering
\includegraphics[width=1\linewidth,height=\textheight,keepaspectratio,alt={Identity recovery on ZebraFish-04. Timelines show, for each annotated fish and frame, whether the track matched to it (within 40 px) carries the fish's identity, under the one-to-one assignment of identities used by IDF1. (a) The first lasting swap of the plain top-view tracker (dashed line, 7.7 s): two touching fish form one large blob and a small fragment (video and segmentation at 7.4 s). (b) Identity recovery from hand-crafted appearance features: IDF1 on the two five-fish sequences offline and live (corrections take effect 2 s after an encounter), and the timeline with the size cue and identity recovery. (c) Identity network trained without labels on the video itself: IDF1 of the plain top view without and with the network, and the timeline with the network.}]{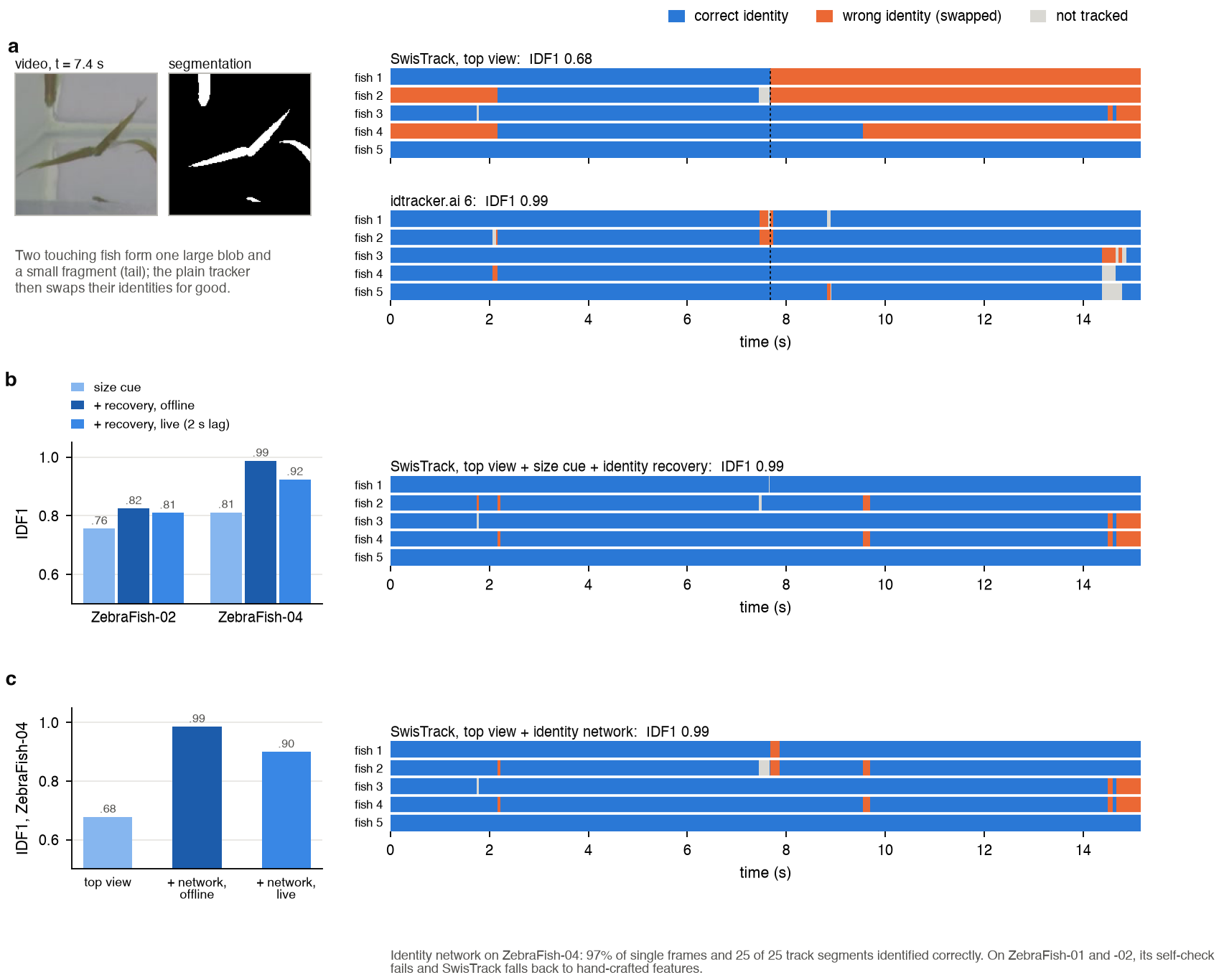}
\caption{\textbf{Identity recovery on ZebraFish-04.} Timelines show, for
each annotated fish and frame, whether the track matched to it (within
40 px) carries the fish's identity, under the one-to-one assignment of
identities used by IDF1. (a) The first lasting swap of the plain
top-view tracker (dashed line, 7.7 s): two touching fish form one large
blob and a small fragment (video and segmentation at 7.4 s). (b)
Identity recovery from hand-crafted appearance features: IDF1 on the two
five-fish sequences offline and live (corrections take effect 2 s after
an encounter), and the timeline with the size cue and identity recovery.
(c) Identity network trained without labels on the video itself: IDF1 of
the plain top view without and with the network, and the timeline with
the network.}
\end{figure}

We therefore added identity recovery (Figure 4b). Each identity learns
the appearance of its animal (size, length, width and intensity
statistics) while the animal is alone. After an encounter, the
appearance of the tracks over the following two seconds is compared with
the models of the identities that entered the encounter, and the
identities are permuted if this explains the appearance much better than
keeping them. Encounters are decided in chronological order, so that
later decisions use corrected models. Identity recovery raised IDF1 on
ZebraFish-04 from 0.81 to 0.99 and on ZebraFish-02 from 0.76 to 0.83,
and changed nothing on the two-fish sequences. Applied live, with
corrections taking effect two seconds after an encounter, it reached
0.92 and 0.81.

Hand-crafted appearance features separate animals that differ in size.
For animals that look alike, we added an identity network (Figure 4c): a
small convolutional network trained on crops of animals that are alone,
rotated to their direction of motion. It needs no manual labels: in
frames in which all N animals are alone, the N tracks must be N
different animals. The network is trained on the longest run of such
frames, labels further runs when it is confident, and is retrained, as
in the first version of idtracker.ai \citep{RomeroFerrero2019}. Training
took 10--30 s on a laptop. On ZebraFish-04, the network identified 97\%
of single frames and all 25 longer track segments correctly, and raised
the IDF1 of the plain top view from 0.68 to 0.99 (0.90 live). On
ZebraFish-02 and ZebraFish-01, where the fish are rarely all alone, the
network did not generalise; a self-check on held-out runs of frames
detected this without ground truth, and SwisTrack fell back to
hand-crafted features, so that the network did not reduce accuracy on
any sequence. The current idtracker.ai removes the need for frames with
all animals alone by contrastive learning \citep{Torrents2026}, which we
adopted for the independent benchmark below.

\subsection{Accuracy and speed compared with other
trackers}\label{accuracy-and-speed-compared-with-other-trackers}

On the three sequences on which all trackers were run (Figure 3;
ZebraFish-01 was tracked only with SwisTrack), SwisTrack with offline
identity recovery exceeded idTracker and idtracker.ai on ZebraFish-02
(0.825 versus 0.623 and 0.428) and ZebraFish-03 (1.000 with two cameras
and 0.986 with the top view alone, versus 0.853 and 0.974), and came
within 0.004 of idtracker.ai on ZebraFish-04 (0.988 versus 0.992).
idtracker.ai failed on ZebraFish-02 (IDF1 0.43), where the fish cluster
at the glass. On a laptop without a CUDA GPU (Apple M4 Pro), SwisTrack
processed each sequence in 3--4 s (300--460 frames per second, including
start-up; top view with size cue) and works live. idTracker needed
32--41 s per sequence and idtracker.ai 35--67 min; both learn the
animals' appearance from the whole video and therefore work offline.
idtracker.ai is designed for a CUDA GPU, with which its authors report
much shorter times \citep{Torrents2026}; we did not have one, so its
times here are an upper bound.

\subsection{Independent benchmarks}\label{independent-benchmarks}

The 3D-ZeF sequences were used to develop and tune SwisTrack, so we also
evaluated it on two public benchmarks (Figure 5, Table 1), although
contrastive identity learning was developed on the first. The
idtracker.ai benchmark \citep{Torrents2026} contains 33 ten-minute
videos of 2 to 100 flies (\emph{Drosophila melanogaster}), mice or
zebrafish with identities validated by people; its public repository
holds the ground truth of 29 of them and of two further zebrafish
videos. We tracked the first 36--71 s (1,036--3,599 frames) of each
video with the segmentation parameters published with the benchmark, and
compared the results with those published for idtracker.ai 6 and TRex on
the whole videos (Figure 5; IDF1 over all frames including crossings,
match distance one body length). SwisTrack used the same pipeline for
all videos: motion tracking with the known number of animals, followed
by contrastive identity learning, which, like idtracker.ai 6, learns the
animals' appearance without labels and without frames in which all
animals are alone (Methods). Depending on a self-check without ground
truth, it assigns identities globally (27 of the 29 videos) or corrects
them after encounters. We developed this step on the zebrafish videos
after a first evaluation with hand-crafted features, and later adjusted
its global assignment on one fly video and then on all videos.

On flies and mice, SwisTrack reached IDF1 above 98\% on 12 of 14 videos
(median 99.9\% for flies and 99.1\% for mice, compared with 99.9\% and
99.3\% for idtracker.ai and 98.9\% and 97.0\% for TRex), and was at
least as accurate as TRex on 10 of them and as idtracker.ai on 6. It was
least accurate on one video of 38 flies (96.4\%) and one of two mice
(89.3\%). On zebrafish, contrastive identity learning raised the median
IDF1 from 95.2\% to 99.9\% (range 99.2--99.96\%, including groups of 80
and 100 fish), compared with 99.99\% for idtracker.ai and 99.8\% for
TRex, but idtracker.ai was more accurate on all 15 videos (median
identity error 0.01\% versus 0.08\%). With three random seeds, results
were identical on 22 of the 29 videos and differed by at most 0.5
percentage points. On an unseen, equally long segment from the middle of
each video, the frozen pipeline reached median IDF1 of 99.8\%, 99.7\%
and 99.9\% for flies, mice and zebrafish, and 99\% or more on 25 of 29
videos, as before (Figure 5a). However, on two fly videos, contrastive
learning lowered IDF1 below that of motion tracking (99.98\% to 97.1\%;
99.94\% to 99.2\%), undetected by its self-check. Motion tracking took
0.09--0.51 times the videos' duration (median 0.29) on the laptop's CPU.
Identity learning added 61--91 s per video on the laptop's integrated
GPU (4--8 min for the mice, whose crops are large), so that the
corrected result took 1.4--11 times the duration of these short clips
(median 2.0). idtracker.ai and TRex needed medians of 0.98 and 3.8 times
the duration of the whole videos on a workstation GPU
\citep{Torrents2026}, but as SwisTrack's training time is largely fixed,
these ratios are not directly comparable. The comparison favours
SwisTrack in two respects: it used the benchmark's segmentation
parameters, whereas the published results are medians over simulated
users who chose them at random; and a motion tracker accumulates
identity errors over time, whereas idtracker.ai and TRex learn the
identities from the whole video, so SwisTrack would probably be less
accurate on the full ten-minute videos.

\begin{figure}
\centering
\includegraphics[width=1\linewidth,height=\textheight,keepaspectratio,alt={Identity accuracy and speed on the idtracker.ai benchmark. (a) Identity errors (100 − IDF1, log scale; IDF1 over all frames including crossings, match distance one body length) for the 29 videos of the benchmark with public ground truth, labelled by the number of animals and replicate. SwisTrack: first 36--71 s of each video, motion only (live; open circles) and with contrastive identity learning (filled circles; where both coincide, only the filled circle is visible); triangles, contrastive identity learning on an unseen segment from the middle of each video. idtracker.ai 6 and TRex: whole ten-minute videos, medians over simulated users with randomly chosen parameters {[}@Torrents2026{]}. Values of 0.01\% and below are shown at 0.01\%. (b) Processing time relative to the duration of the video (log scale): SwisTrack on an Apple M4 Pro laptop (motion tracking on its CPU, identity learning on its integrated GPU), idtracker.ai 6 and TRex on a workstation with an NVIDIA RTX 4090 GPU, as published (including training and, for TRex, preprocessing with TGrabs).}]{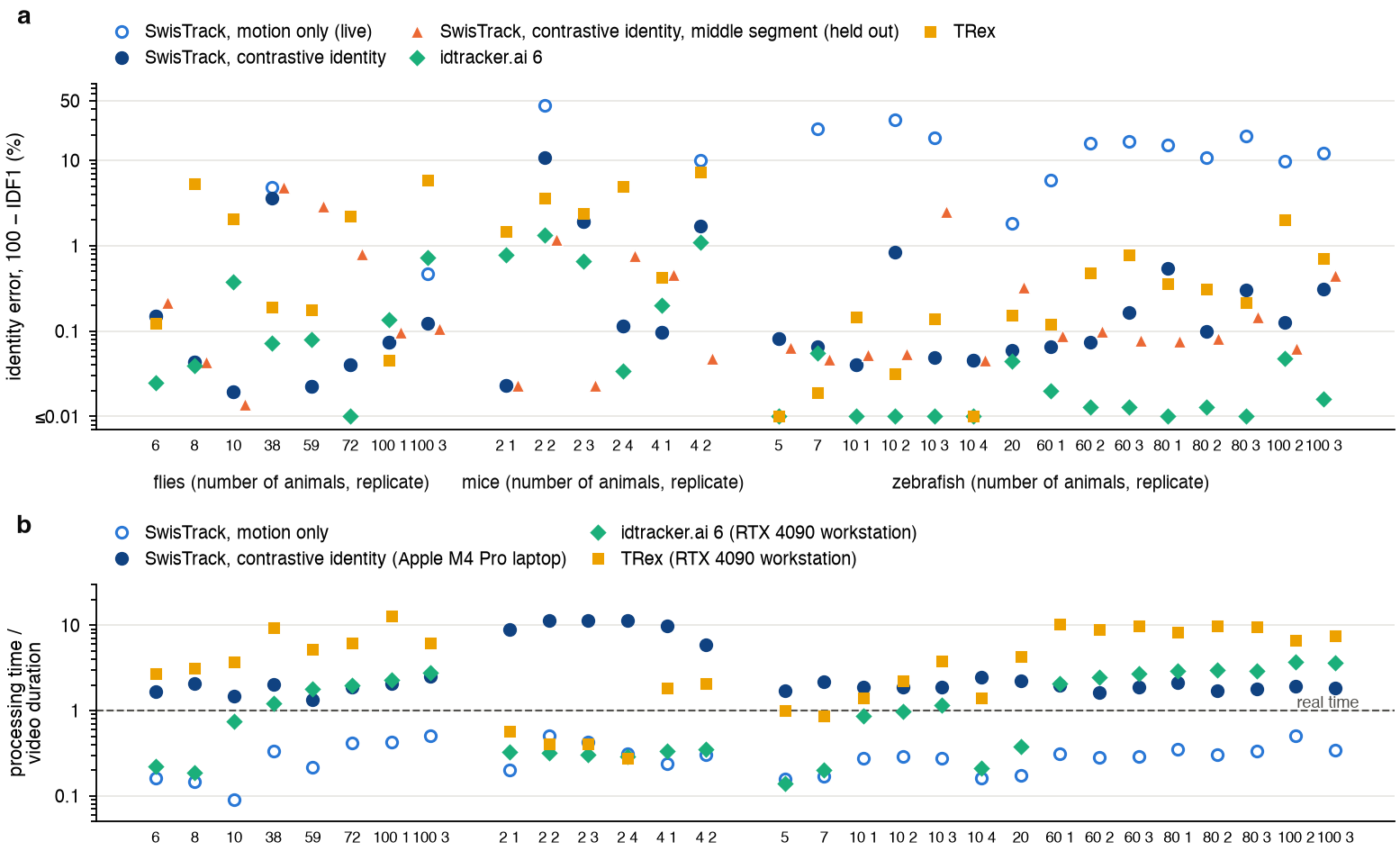}
\caption{\textbf{Identity accuracy and speed on the idtracker.ai
benchmark.} (a) Identity errors (100 − IDF1, log scale; IDF1 over all
frames including crossings, match distance one body length) for the 29
videos of the benchmark with public ground truth, labelled by the number
of animals and replicate. SwisTrack: first 36--71 s of each video,
motion only (live; open circles) and with contrastive identity learning
(filled circles; where both coincide, only the filled circle is
visible); triangles, contrastive identity learning on an unseen segment
from the middle of each video. idtracker.ai 6 and TRex: whole ten-minute
videos, medians over simulated users with randomly chosen parameters
\citep{Torrents2026}. Values of 0.01\% and below are shown at 0.01\%.
(b) Processing time relative to the duration of the video (log scale):
SwisTrack on an Apple M4 Pro laptop (motion tracking on its CPU,
identity learning on its integrated GPU), idtracker.ai 6 and TRex on a
workstation with an NVIDIA RTX 4090 GPU, as published (including
training and, for TRex, preprocessing with TGrabs).}
\end{figure}

AnimalTrack \citep{Zhang2023AT} contains 58 videos of ten species filmed
outdoors, in which animals cannot be separated from the background by
subtraction. We fine-tuned a YOLO11s detector on 28 of its 32 training
videos and tuned SwisTrack's tracker on the other four, then tracked the
26 test videos with SwisTrack and, using the same detector, with
ByteTrack \citep{Zhang2022} and BoT-SORT \citep{Aharon2022} as
implemented in Ultralytics (default settings, not tuned). SwisTrack
reached HOTA 0.390 and IDF1 0.449, compared with 0.368 and 0.420 for
ByteTrack and 0.398 and 0.447 for BoT-SORT, and made half as many
identity switches (1,418 versus 3,099 and 2,628), with the highest
association accuracy. BoT-SORT, which compensates camera motion,
detected more animals and reached the highest HOTA; SwisTrack's own
camera-motion compensation, added in the worked example below, is an
option that is off in Table 1. The trackers evaluated with the
benchmark, which used other detectors, reached HOTA 0.306--0.470
\citep{Zhang2023AT}; on this benchmark, the detector rather than the
tracker appears to limit accuracy.

\begin{longtable}[]{@{}lrrrrr@{}}
\caption{\textbf{Tracking animals in the wild (AnimalTrack).} IDF1
(identity accuracy), HOTA (combined detection and association accuracy),
its detection and association components (DetA, AssA) and identity
switches on all 26 test videos (13,167 frames); IDF1 and switches with
boxes matched at IoU ≥ 0.5, HOTA averaged over IoU thresholds; the same
YOLO11s detector for all trackers.}\tabularnewline
\toprule\noalign{}
Tracker & IDF1 & HOTA & DetA & AssA & ID switches \\
\midrule\noalign{}
\endfirsthead
\toprule\noalign{}
Tracker & IDF1 & HOTA & DetA & AssA & ID switches \\
\midrule\noalign{}
\endhead
\bottomrule\noalign{}
\endlastfoot
SwisTrack & 0.449 & 0.390 & 0.364 & 0.423 & 1,418 \\
ByteTrack & 0.420 & 0.368 & 0.391 & 0.354 & 3,099 \\
BoT-SORT & 0.447 & 0.398 & 0.413 & 0.394 & 2,628 \\
\end{longtable}

\subsection{Development by a coding
agent}\label{development-by-a-coding-agent}

All new code was written by a coding agent (Claude Code with Claude Opus
5.5 \citep{Anthropic2026}) in sessions between 23 November and 7
December 2026, directed by a researcher with short requests (Figure 6a).
The agent made 92 commits (and 5 merges) that added 12,847 lines
(algorithms, tools, tests, benchmarks and documentation; 8,659 of C++)
to a code base of about 23,500 lines of C++. Examples of the
researcher's requests, verbatim, and the agent's work: ``What is the
current best way to do tracking and data association? Make this really
good'' (the multi-object tracker, blob splitting, and the synthetic
benchmark and evaluation tools); ``Can you also compare with idtracker,
not just idtracker.ai?'' (the agent found the 2014 MATLAB source,
patched it to run under GNU Octave and fixed a 64-bit bug in its C
extensions). Figure 6a quotes the other requests.

\begin{figure}
\centering
\includegraphics[width=1\linewidth,height=\textheight,keepaspectratio,alt={Development by a coding agent, and a worked example. (a) Lines added per commit (bars, coloured by the kind of change, classified from the commit message) and cumulative lines added (line, right axis) for the 92 commits of the modernisation, in order (merges and the overview video not counted). Numbers mark the commits that answered the researcher's requests, quoted verbatim and numbered in commit order. (b--d) Adapting SwisTrack to a video on which it did poorly. (b) AnimalTrack deer\_1: the camera follows a running herd (left: a frame with SwisTrack's tracks after the adaptation), moving by a median of 36 px per frame (right; global motion between consecutive frames, estimated from background features). (c) The diagnosis, in order (HOTA on deer\_1, the same detector for all): SwisTrack with the settings tuned on four other videos; with fewer duplicate detections (non-maximum suppression at IoU 0.3); the best of six changes of tracker settings; BoT-SORT with and without its camera-motion compensation; SwisTrack with the new camera-motion compensation; and, in addition, without the apparent-size cue, which was not kept because it lowered accuracy on other deer videos. (d) Camera-motion compensation on all seven deer videos of AnimalTrack (HOTA). *Training videos: the detector was trained on every third frame of these videos, so their scores are higher than on unseen videos.}]{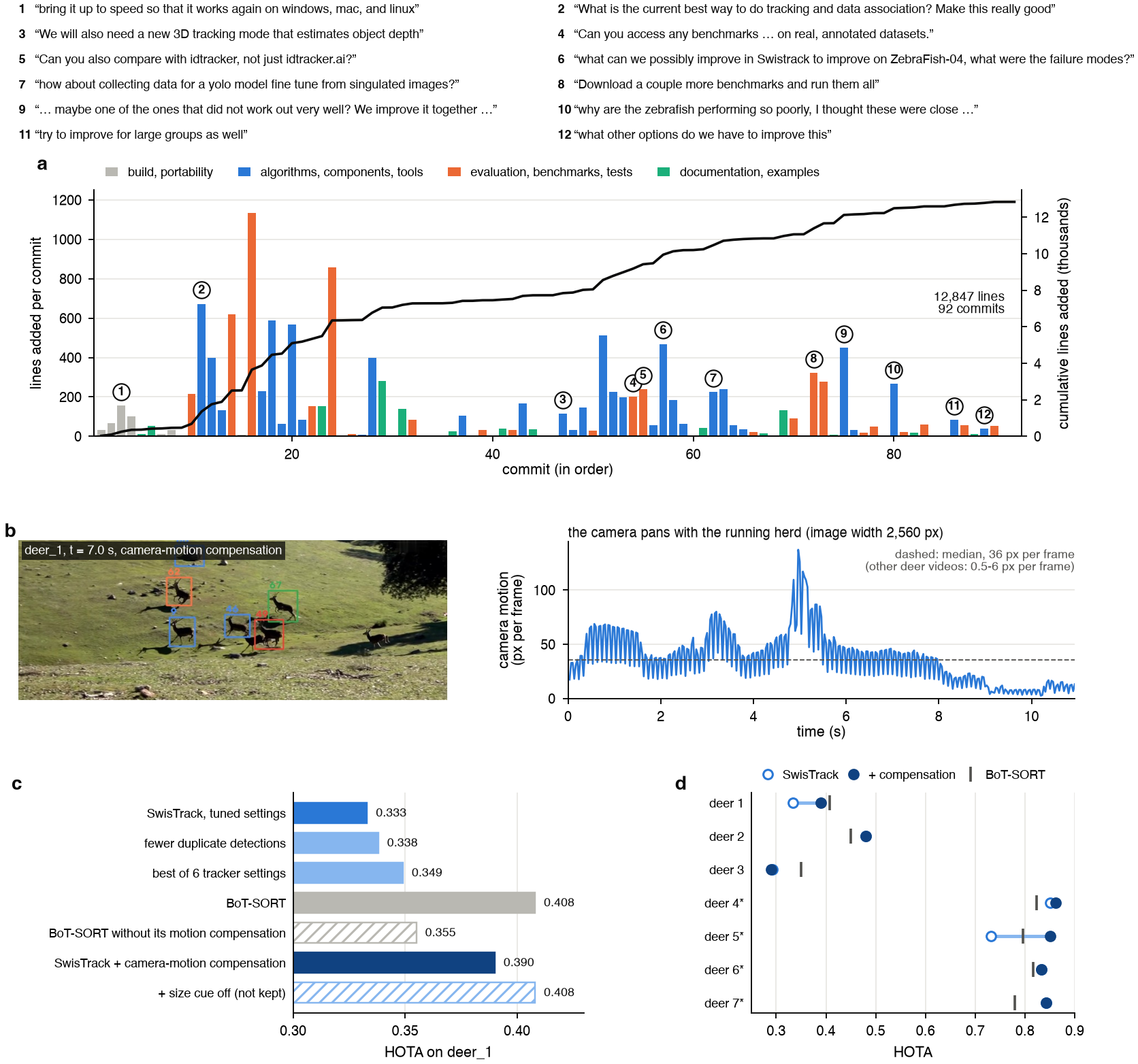}
\caption{\textbf{Development by a coding agent, and a worked example.}
(a) Lines added per commit (bars, coloured by the kind of change,
classified from the commit message) and cumulative lines added (line,
right axis) for the 92 commits of the modernisation, in order (merges
and the overview video not counted). Numbers mark the commits that
answered the researcher's requests, quoted verbatim and numbered in
commit order. (b--d) Adapting SwisTrack to a video on which it did
poorly. (b) AnimalTrack deer\_1: the camera follows a running herd
(left: a frame with SwisTrack's tracks after the adaptation), moving by
a median of 36 px per frame (right; global motion between consecutive
frames, estimated from background features). (c) The diagnosis, in order
(HOTA on deer\_1, the same detector for all): SwisTrack with the
settings tuned on four other videos; with fewer duplicate detections
(non-maximum suppression at IoU 0.3); the best of six changes of tracker
settings; BoT-SORT with and without its camera-motion compensation;
SwisTrack with the new camera-motion compensation; and, in addition,
without the apparent-size cue, which was not kept because it lowered
accuracy on other deer videos. (d) Camera-motion compensation on all
seven deer videos of AnimalTrack (HOTA). *Training videos: the detector
was trained on every third frame of these videos, so their scores are
higher than on unseen videos.}
\end{figure}

The agent's work was checked at three levels: unit tests for each
algorithm, end-to-end benchmarks against ground truth, and review of the
changes by the researcher. The benchmarks caught errors that the agent
then corrected: a first version of identity recovery reduced accuracy on
two sequences, and the identity network initially reduced accuracy on
ZebraFish-02, which led to the self-check. The agent also made errors
that only the researcher could catch, such as describing the cockroaches
in an example video as fish.

\subsection{A worked example: adapting the tracker to a moving
camera}\label{a-worked-example-adapting-the-tracker-to-a-moving-camera}

To show how a researcher and an agent adapt the software to new data,
the researcher asked the agent to pick a video on which SwisTrack had
done poorly: ``maybe one of the ones that did not work out very well? We
improve it together and then use that example''. The researcher chose
deer\_1 of AnimalTrack, in which the camera follows a running herd of
deer (Figure 6b). There, SwisTrack reached HOTA 0.333 and BoT-SORT 0.408
with the same detections. The agent found that SwisTrack split deer into
many short tracks rather than swapping them, and tested explanations in
turn (Figure 6c). Removing duplicate detections and six changes of
tracker settings raised HOTA by at most 0.016. The decisive test was an
ablation of the competitor: without its camera-motion compensation,
BoT-SORT dropped to HOTA 0.355, close to SwisTrack. The camera moved by
a median of 36 px per frame and up to 137 px; in the other six deer
videos, the median was 0.5--6 px.

The agent then added camera-motion compensation to SwisTrack's tracker,
as an option with unit tests (481 lines; supplementary material, S3). On
deer\_1, it raised HOTA to 0.390 and IDF1 from 0.42 to 0.51. Switching
off the apparent-size cue in addition matched BoT-SORT (HOTA 0.408; IDF1
0.549 versus 0.529). Because both changes had been chosen on deer\_1
itself, the researcher asked the agent to ``test against the other deer
examples'': the two other deer test videos and four deer training videos
(Figure 6d). Camera-motion compensation lowered HOTA by at most 0.003 on
any of them and raised it from 0.732 to 0.850 on deer\_5, the other
video with a moving camera. Switching off the size cue lowered HOTA on
three of the six videos, by up to 0.075, and was not kept. On all 26
test videos, camera-motion compensation changed HOTA from 0.390 to 0.391
and reduced identity switches from 1,418 to 1,308, so it is an option
for footage from moving cameras rather than a new default. With it,
SwisTrack exceeded BoT-SORT on five of the seven deer videos.

\section{Discussion}\label{discussion}

\textbf{Improved tracking.} On flies, mice and fish, SwisTrack now
tracks identities with an accuracy comparable to offline
appearance-learning tools, though in groups of fish idtracker.ai remains
more accurate. Motion tracking runs faster than real time on a laptop's
CPU, and identity learning adds one to eight minutes on its integrated
GPU. The key components are general: motion-based association with
recovery from occlusions, depth cues, and identity recovery that uses
appearance only where motion is ambiguous, with an appearance model
learned from the video itself. In large groups, the key was to contrast
each animal with all others alone in the same frame, and to place
identity changes where animals came closest. Combining a live motion
tracker with appearance models that are learned continuously, rather
than from the whole video, could provide the advantages of both.

\textbf{Limitations of the evaluation.} The 3D-ZeF evaluation used four
short sequences of one species that were also used for development and
tuning, and a few crossings decide each score. The other benchmarks
address this with 29 laboratory videos of three species and 26 videos of
ten species in the wild. However, we tracked only 36--71 s of each video
of the idtracker.ai benchmark, its ground truth was validated from
idtracker.ai's output, and the published results for idtracker.ai and
TRex come from simulated users and other hardware \citep{Torrents2026},
so the comparison is approximate. Contrastive identity learning was
developed on the first segments of these videos; on unseen middle
segments, its median accuracy held, but it was up to 2.9 points lower on
some videos. Animals that cluster for long periods (ZebraFish-02, the
mouse videos) remain difficult for all methods, and in the wild, the
detector limits accuracy more than the tracker does.

\textbf{A new paradigm for research software.} Research software has
faced a dilemma between general tools, which grow options, dependencies
and maintenance costs \citep{Lehman1980, Xu2015}, and specific tools,
which serve one lab and are often abandoned \citep{Mangul2019}. Coding
agents offer a third way: the project maintains a small set of tested
building blocks, benchmarks and instructions, and each user's agent
adapts it. This differs from packaging research code as fixed tools for
agents \citep{Miao2025, Gao2025}: here the agent may change the code
itself, and improvements return to the project as pull requests, which
maintainers already accept at high rates when they come from agents
\citep{Watanabe2025}. Maintainers' work shifts from implementing
features to curating tests, benchmarks and documentation for agents, and
to reviewing contributions. Users without programming experience could
obtain a tool for their exact problem.

The development of SwisTrack illustrates what this division of labour
looks like in practice. The researcher set goals and made the decisions
that required judgement: which problems mattered, which comparisons were
fair, when to stop, and what to publish. The agent did the work that
previously made such projects impractical for a single researcher:
updating decades-old code for current compilers and libraries,
implementing algorithms from the literature, finding and patching other
groups' software to run comparisons, and analysing failures. Benchmarks
were central to both roles. They told the agent whether a change helped,
and they let the researcher judge the agent's work without reading every
line of code. The worked example on deer shows this division within one
session, including an evaluation, requested by the researcher, that
rejected a change that had looked like an improvement. A project that
wants to be adapted by agents should therefore invest first in its
benchmarks and evaluation tools, including tools that measure accuracy
without ground truth, because most users will not have annotated data.

\textbf{Risks.} Agents make errors, some of them confidently, and users
may not notice them \citep{Perry2023}; adapted pipelines must therefore
be validated against ground truth or other checks, which the project
should make easy \citep{Bridgeford2026}. Productivity gains are not
guaranteed: experienced developers were slower with AI tools on mature
code bases while believing they were faster \citep{Becker2025}.
Adaptations tuned on a single recording or benchmark can overfit it:
switching off the size cue matched the best competitor on deer\_1 but
lowered accuracy on other deer videos, and contrastive identity
learning, tuned on one part of a benchmark, lowered accuracy on two
unseen segments, so adaptations should be validated on other recordings
of the same kind. Agent-made changes must be recorded (configurations,
versions, commits) for reproducibility. Agents execute code and install
packages on users' computers, which requires care with permissions and
downloads, including hallucinated package names \citep{Spracklen2025}.
Access to capable agents costs money and depends on commercial models;
open models may reduce this dependence. If users interact only through
agents, the user community that sustains open-source projects may weaken
\citep{Koren2026}; contributions as pull requests counteract this.
Finally, contributions from many agents could recreate feature bloat in
the shared code base unless maintainers keep the core lean and require
tests and benchmarks for every addition.

\textbf{Outlook.} The approach is not specific to tracking. Any research
software with a clear measure of success (a benchmark, a reference
dataset or a physical check) can be structured as building blocks, tests
and instructions for agents. As agents become more capable, the limiting
resource will be the quality of these measures and the judgement of the
researchers who define them.

\section{Methods}\label{methods}

\subsection{Software}\label{software}

SwisTrack 4.3 is written in C++17 with OpenCV and wxWidgets, and
continuous integration builds and tests it on Linux, macOS and Windows
(supplementary material, S1).

\subsection{Multi-object tracking}\label{multi-object-tracking}

Each track has a constant-velocity Kalman filter \citep{Kalman1960}. In
each frame, detections are assigned to tracks by optimal assignment
\citep{Kuhn1955} in four stages that follow ByteTrack \citep{Zhang2022}
and OC-SORT \citep{Cao2023}: confirmed tracks with high-confidence
detections; tracks seen in the previous frame with the remaining
low-confidence detections; the remaining confirmed tracks with the
remaining high-confidence detections, measured from their last
observation; and tentative tracks. The cost of an association is the
squared Mahalanobis distance of the detection to the track's prediction,
divided by the 99.9\% chi-square gate, plus optional terms for the
direction of motion and for the apparent size (weight 0.5 in our
experiments). When the number of animals N is known, only N identities
are used, and a newly confirmed track takes the identity of the closest
lost track. Blobs of touching animals are split by fitting Gaussians of
the shape of a single animal. With a moving camera, a similarity
transform between consecutive frames is fitted by RANSAC to corners
followed on the background, outside the boxes of the animals, and
applied to the tracks before prediction, as in BoT-SORT
\citep{Aharon2022}. For 3D tracking, viewing rays matched across
calibrated cameras are intersected and tracked in three dimensions.
Details and default parameters are in supplementary material, S2--S6.

\subsection{Identity recovery}\label{identity-recovery-1}

Tracks closer than a distance (40 px for 3D-ZeF) are in an encounter.
Each identity's model is the running mean and scatter of appearance
features (log area, length, width and intensity statistics of the blob)
of its track while it is alone. When an encounter ends, the features of
each involved track over the next 120 frames are compared with the
models of the identities that entered it (Mahalanobis distance), and the
optimal permutation of identities is accepted if it reduces the cost by
a clear margin (supplementary material, S7).

\subsection{Identity network}\label{identity-network}

\texttt{train\_identity.py} trains a small convolutional network (four
convolutional blocks, 16 to 64 channels) on crops of animals that are
alone, rotated to the animal's axis and direction of motion, in at most
five rounds of labelling and retraining. The network is used only if, in
a self-check, it names N different animals in at least 80\% of the runs
of frames on which it was not trained. Details are in supplementary
material, S7.

\subsection{Contrastive identity
learning}\label{contrastive-identity-learning}

\texttt{contrastive\_identity.py} learns an embedding of the animals'
appearance from crops of animals that are alone, grouped into tracklets
(runs of frames in which a track is alone): each crop must be closer to
another crop of its tracklet than to the crops of the other tracklets
alone in the same frame (3,000 training steps). The tracklets are
clustered into N groups, starting from the frame with the most
tracklets. If tracklets that are alone in the same frame rarely share a
cluster (less than 0.05 times as often as by chance), identities are
assigned globally, smoothed along each track and refined; otherwise, the
embedding is the appearance for identity recovery (supplementary
material, S8).

\subsection{Evaluation}\label{evaluation}

\texttt{swistrack-eval} computes CLEAR MOT \citep{Bernardin2008}, IDF1
\citep{Ristani2016} and HOTA \citep{Luiten2021} for point targets (match
if the distance is at most a threshold; HOTA similarity 1 −
distance/threshold) or for boxes (match if the intersection over union
is at least a minimum; similarity = intersection over union). Its
implementation follows py-motmetrics (CLEAR MOT, IDF1) and TrackEval
(HOTA) and was cross-checked against an independent implementation on
150 random cases. To combine several videos, frames and identities are
offset per video.

\subsection{Benchmarks}\label{benchmarks}

Synthetic videos were generated with \texttt{swistrack-synth} (five
scenarios, 600 frames, three seeds) and scored with a 10 px threshold.
3D-ZeF \citep{Pedersen2020}: the four training sequences (the test
sequences have no public ground truth), scored in the top view with a 40
px threshold (about half a fish length) and in 3D at 3 cm. idtracker.ai
6.0.14 \citep{Torrents2026} used the same segmentation as SwisTrack, and
idTracker \citep{PerezEscudero2014} (2014 version, run under GNU Octave
11.3) a comparable one. Times were measured on an Apple M4 Pro laptop
(48 GB) without other load.

idtracker.ai benchmark \citep{Torrents2026}: the first 1.2 GB of each
video was downloaded; SwisTrack used the segmentation parameters, arena
and body length provided with the benchmark for each video, a maximum
distance of one body length and size weight 0.5. Unseen segments: the
same number of bytes from the first keyframe after each video's
midpoint, with the code frozen (supplementary material, S9). Results for
idtracker.ai 6 and TRex 1.1.9 are the published medians (source data of
Figure 1 of \citet{Torrents2026}). SwisTrack's times are the fastest of
three runs, as the laptop was not always idle (supplementary material,
S9).

AnimalTrack \citep{Zhang2023AT}: a YOLO11s detector \citep{Jocher2024}
was fine-tuned on 28 training videos, and four further training videos
were held out to tune SwisTrack's tracker. ByteTrack and BoT-SORT were
run with Ultralytics 8.4 and its default settings, with the same
detector and confidence threshold (0.1); boxes were matched at IoU ≥
0.5. All settings, including those of the worked example and of the
camera-motion estimate in Figure 6b, are in supplementary material, S9.

\subsection{Development with a coding
agent}\label{development-with-a-coding-agent}

The agent (Claude Code desktop application) planned, wrote code, ran
builds, tests and benchmarks, and committed in small commits. The
researcher (the author, one of SwisTrack's original developers) approved
installations, downloads and pushes to the public repository, and
reviewed the pull requests. Line counts are from
\texttt{git\ log\ -\/-numstat} (added lines, without the overview video
and its subtitles); the size of the code base is that of SwisTrack's own
active C++ code before the modernisation (Code/core, Code/gui and
Code/batch; about 49,000 lines including third-party libraries and code
that was never ported). The use of AI tools for software development and
for drafting this manuscript is declared here; the agent is not an
author, and the author takes responsibility for the content.

\section{Data accessibility}\label{data-accessibility}

SwisTrack, and the scripts that download, prepare and run all
benchmarks, are at \url{https://github.com/correlllab/swistrack} (GNU
GPL v3). The benchmark data are available from their sources
\citep{Pedersen2020, Zhang2023AT, Torrents2026}.

\section{Use of generative AI}\label{use-of-generative-ai}

Generative AI is part of the method itself. SwisTrack is meant to be
installed, configured and extended by each user's coding agent: a user
pastes the repository's address into the agent, which follows the
instructions for coding agents in the README to build SwisTrack and
assemble a pipeline for the user's videos. In the work reported here, a
coding agent (Claude Code with Claude Opus 5.5, Anthropic; 23 November
to 11 December 2026) wrote all new code, ran the benchmarks and
analyses, and wrote and ran the code that produced the figures, directed
by the researcher, who decided the goals, the comparisons and what to
report (Methods). The same agent drafted this manuscript from the
repository and the benchmark outputs, and a second agent session
reviewed it as a referee. The author takes full responsibility for its
contents.

\bibliography{references}

\begin{thebibliography}{65}
\providecommand{\natexlab}[1]{#1}
\providecommand{\url}[1]{\texttt{#1}}
\expandafter\ifx\csname urlstyle\endcsname\relax
  \providecommand{\doi}[1]{doi: #1}\else
  \providecommand{\doi}{doi: \begingroup \urlstyle{rm}\Url}\fi

\bibitem[Dell et~al.(2014)Dell, Bender, Branson, Couzin, de~Polavieja, Noldus,
  Pérez-Escudero, Perona, Straw, Wikelski, and Brose]{Dell2014}
Anthony~I. Dell, John~A. Bender, Kristin Branson, Iain~D. Couzin, Gonzalo~G.
  de~Polavieja, Lucas~P.J.J. Noldus, Alfonso Pérez-Escudero, Pietro Perona,
  Andrew~D. Straw, Martin Wikelski, and Ulrich Brose.
\newblock {Automated image-based tracking and its application in ecology}.
\newblock \emph{Trends in Ecology \& Evolution}, 29\penalty0 (7):\penalty0
  417–428, 2014.
\newblock \doi{10.1016/j.tree.2014.05.004}.

\bibitem[Pereira et~al.(2020)Pereira, Shaevitz, and Murthy]{Pereira2020}
Talmo~D. Pereira, Joshua~W. Shaevitz, and Mala Murthy.
\newblock {Quantifying behavior to understand the brain}.
\newblock \emph{Nature Neuroscience}, 23\penalty0 (12):\penalty0 1537–1549,
  2020.
\newblock \doi{10.1038/s41593-020-00734-z}.

\bibitem[Branson et~al.(2009)Branson, Robie, Bender, Perona, and
  Dickinson]{Branson2009}
Kristin Branson, Alice~A Robie, John Bender, Pietro Perona, and Michael~H
  Dickinson.
\newblock {High-throughput ethomics in large groups of Drosophila}.
\newblock \emph{Nature Methods}, 6\penalty0 (6):\penalty0 451–457, 2009.
\newblock \doi{10.1038/nmeth.1328}.

\bibitem[Correll et~al.(2006)Correll, Sempo, De~Meneses, Halloy, Deneubourg,
  and Martinoli]{Correll2006}
Nikolaus Correll, Gregory Sempo, Yuri~Lopez De~Meneses, Jose Halloy, Jean-louis
  Deneubourg, and Alcherio Martinoli.
\newblock {SwisTrack: A Tracking Tool for Multi-Unit Robotic and Biological
  Systems}.
\newblock In \emph{2006 IEEE/RSJ International Conference on Intelligent Robots
  and Systems}, page 2185–2191. IEEE, 2006.
\newblock \doi{10.1109/iros.2006.282558}.

\bibitem[Lochmatter et~al.(2008)Lochmatter, Roduit, Cianci, Correll, Jacot, and
  Martinoli]{Lochmatter2008}
Thomas Lochmatter, Pierre Roduit, Chris Cianci, Nikolaus Correll, Jacques
  Jacot, and Alcherio Martinoli.
\newblock {SwisTrack - A Flexible Open Source Tracking Software for Multi-Agent
  Systems}.
\newblock In \emph{2008 IEEE/RSJ International Conference on Intelligent Robots
  and Systems}, page 4004–4010. IEEE, 2008.
\newblock \doi{10.1109/iros.2008.4650937}.

\bibitem[Rodriguez et~al.(2018)Rodriguez, Zhang, Klaminder, Brodin, Andersson,
  and Andersson]{Rodriguez2018}
Alvaro Rodriguez, Hanqing Zhang, Jonatan Klaminder, Tomas Brodin, Patrik~L.
  Andersson, and Magnus Andersson.
\newblock {\textit{ToxTrac}: A fast and robust software for tracking
  organisms}.
\newblock \emph{Methods in Ecology and Evolution}, 9\penalty0 (3):\penalty0
  460–464, 2018.
\newblock \doi{10.1111/2041-210x.12874}.

\bibitem[Pérez-Escudero et~al.(2014)Pérez-Escudero, Vicente-Page, Hinz,
  Arganda, and de~Polavieja]{PerezEscudero2014}
Alfonso Pérez-Escudero, Julián Vicente-Page, Robert~C Hinz, Sara Arganda, and
  Gonzalo~G de~Polavieja.
\newblock {idTracker: tracking individuals in a group by automatic
  identification of unmarked animals}.
\newblock \emph{Nature Methods}, 11\penalty0 (7):\penalty0 743–748, 2014.
\newblock \doi{10.1038/nmeth.2994}.

\bibitem[Romero-Ferrero et~al.(2019)Romero-Ferrero, Bergomi, Hinz, Heras, and
  de~Polavieja]{RomeroFerrero2019}
Francisco Romero-Ferrero, Mattia~G. Bergomi, Robert~C. Hinz, Francisco J.~H.
  Heras, and Gonzalo~G. de~Polavieja.
\newblock {idtracker.ai: tracking all individuals in small or large collectives
  of unmarked animals}.
\newblock \emph{Nature Methods}, 16\penalty0 (2):\penalty0 179–182, 2019.
\newblock \doi{10.1038/s41592-018-0295-5}.

\bibitem[Walter and Couzin(2021)]{Walter2021}
Tristan Walter and Iain~D Couzin.
\newblock {TRex, a fast multi-animal tracking system with markerless
  identification, and 2D estimation of posture and visual fields}.
\newblock \emph{eLife}, 10, 2021.
\newblock \doi{10.7554/elife.64000}.

\bibitem[Torrents et~al.(2026)Torrents, Costa, and de~Polavieja]{Torrents2026}
Jordi Torrents, Tiago Costa, and Gonzalo de~Polavieja.
\newblock {New idtracker.ai rethinks multi-animal tracking as a representation
  learning problem to increase accuracy and reduce tracking time}.
\newblock \emph{eLife}, 14:\penalty0 RP107602, 2026.
\newblock \doi{10.7554/elife.107602}.

\bibitem[Mersch et~al.(2013)Mersch, Crespi, and Keller]{Mersch2013}
Danielle~P. Mersch, Alessandro Crespi, and Laurent Keller.
\newblock {Tracking Individuals Shows Spatial Fidelity Is a Key Regulator of
  Ant Social Organization}.
\newblock \emph{Science}, 340\penalty0 (6136):\penalty0 1090–1093, 2013.
\newblock \doi{10.1126/science.1234316}.

\bibitem[Mathis et~al.(2018)Mathis, Mamidanna, Cury, Abe, Murthy, Mathis, and
  Bethge]{Mathis2018}
Alexander Mathis, Pranav Mamidanna, Kevin~M. Cury, Taiga Abe, Venkatesh~N.
  Murthy, Mackenzie~Weygandt Mathis, and Matthias Bethge.
\newblock {DeepLabCut: markerless pose estimation of user-defined body parts
  with deep learning}.
\newblock \emph{Nature Neuroscience}, 21\penalty0 (9):\penalty0 1281–1289,
  2018.
\newblock \doi{10.1038/s41593-018-0209-y}.

\bibitem[Pereira et~al.(2022)Pereira, Tabris, Matsliah, Turner, Li,
  Ravindranath, Papadoyannis, Normand, Deutsch, Wang, McKenzie-Smith, Mitelut,
  Castro, D’Uva, Kislin, Sanes, Kocher, Wang, Falkner, Shaevitz, and
  Murthy]{Pereira2022}
Talmo~D. Pereira, Nathaniel Tabris, Arie Matsliah, David~M. Turner, Junyu Li,
  Shruthi Ravindranath, Eleni~S. Papadoyannis, Edna Normand, David~S. Deutsch,
  Z.~Yan Wang, Grace~C. McKenzie-Smith, Catalin~C. Mitelut, Marielisa~Diez
  Castro, John D’Uva, Mikhail Kislin, Dan~H. Sanes, Sarah~D. Kocher, Samuel
  S.-H. Wang, Annegret~L. Falkner, Joshua~W. Shaevitz, and Mala Murthy.
\newblock {SLEAP: A deep learning system for multi-animal pose tracking}.
\newblock \emph{Nature Methods}, 19\penalty0 (4):\penalty0 486–495, 2022.
\newblock \doi{10.1038/s41592-022-01426-1}.

\bibitem[Bewley et~al.(2016)Bewley, Ge, Ott, Ramos, and Upcroft]{Bewley2016}
Alex Bewley, Zongyuan Ge, Lionel Ott, Fabio Ramos, and Ben Upcroft.
\newblock {Simple online and realtime tracking}.
\newblock In \emph{2016 IEEE International Conference on Image Processing
  (ICIP)}, page 3464–3468. IEEE, 2016.
\newblock \doi{10.1109/icip.2016.7533003}.

\bibitem[Wojke et~al.(2017)Wojke, Bewley, and Paulus]{Wojke2017}
Nicolai Wojke, Alex Bewley, and Dietrich Paulus.
\newblock {Simple online and realtime tracking with a deep association metric}.
\newblock In \emph{2017 IEEE International Conference on Image Processing
  (ICIP)}, page 3645–3649. IEEE, 2017.
\newblock \doi{10.1109/icip.2017.8296962}.

\bibitem[Zhang et~al.(2022)Zhang, Sun, Jiang, Yu, Weng, Yuan, Luo, Liu, and
  Wang]{Zhang2022}
Yifu Zhang, Peize Sun, Yi~Jiang, Dongdong Yu, Fucheng Weng, Zehuan Yuan, Ping
  Luo, Wenyu Liu, and Xinggang Wang.
\newblock \emph{{ByteTrack: Multi-object Tracking by Associating Every
  Detection Box}}, page 1–21.
\newblock Springer Nature Switzerland, 2022.
\newblock \doi{10.1007/978-3-031-20047-2_1}.

\bibitem[Cao et~al.(2023)Cao, Pang, Weng, Khirodkar, and Kitani]{Cao2023}
Jinkun Cao, Jiangmiao Pang, Xinshuo Weng, Rawal Khirodkar, and Kris Kitani.
\newblock {Observation-Centric SORT: Rethinking SORT for Robust Multi-Object
  Tracking}.
\newblock In \emph{2023 IEEE/CVF Conference on Computer Vision and Pattern
  Recognition (CVPR)}, page 9686–9696. IEEE, 2023.
\newblock \doi{10.1109/cvpr52729.2023.00934}.

\bibitem[Zhang et~al.(2023)Zhang, Gao, Xiao, and Fan]{Zhang2023AT}
Libo Zhang, Junyuan Gao, Zhen Xiao, and Heng Fan.
\newblock {AnimalTrack: A Benchmark for Multi-Animal Tracking in the Wild}.
\newblock \emph{International Journal of Computer Vision}, 131\penalty0
  (2):\penalty0 496–513, 2023.
\newblock \doi{10.1007/s11263-022-01711-8}.

\bibitem[Lehman(1980)]{Lehman1980}
M.M. Lehman.
\newblock {Programs, life cycles, and laws of software evolution}.
\newblock \emph{Proceedings of the IEEE}, 68\penalty0 (9):\penalty0
  1060–1076, 1980.
\newblock \doi{10.1109/proc.1980.11805}.

\bibitem[Xu et~al.(2015)Xu, Jin, Fan, Zhou, Pasupathy, and Talwadker]{Xu2015}
Tianyin Xu, Long Jin, Xuepeng Fan, Yuanyuan Zhou, Shankar Pasupathy, and Rukma
  Talwadker.
\newblock {Hey, you have given me too many knobs!: understanding and dealing
  with over-designed configuration in system software}.
\newblock In \emph{Proceedings of the 2015 10th Joint Meeting on Foundations of
  Software Engineering}, ESEC/FSE′15, page 307–319. ACM, 2015.
\newblock \doi{10.1145/2786805.2786852}.

\bibitem[Siepel(2019)]{Siepel2019}
Adam Siepel.
\newblock {Challenges in funding and developing genomic software: roots and
  remedies}.
\newblock \emph{Genome Biology}, 20\penalty0 (1), 2019.
\newblock \doi{10.1186/s13059-019-1763-7}.

\bibitem[Carver et~al.(2022)Carver, Weber, Ram, Gesing, and Katz]{Carver2022}
Jeffrey~C. Carver, Nic Weber, Karthik Ram, Sandra Gesing, and Daniel~S. Katz.
\newblock {A survey of the state of the practice for research software in the
  United States}.
\newblock \emph{PeerJ Computer Science}, 8:\penalty0 e963, 2022.
\newblock \doi{10.7717/peerj-cs.963}.

\bibitem[Mangul et~al.(2019)Mangul, Mosqueiro, Abdill, Duong, Mitchell, Sarwal,
  Hill, Brito, Littman, Statz, Lam, Dayama, Grieneisen, Martin, Flint, Eskin,
  and Blekhman]{Mangul2019}
Serghei Mangul, Thiago Mosqueiro, Richard~J. Abdill, Dat Duong, Keith Mitchell,
  Varuni Sarwal, Brian Hill, Jaqueline Brito, Russell~Jared Littman, Benjamin
  Statz, Angela Ka-Mei Lam, Gargi Dayama, Laura Grieneisen, Lana~S. Martin,
  Jonathan Flint, Eleazar Eskin, and Ran Blekhman.
\newblock {Challenges and recommendations to improve the installability and
  archival stability of omics computational tools}.
\newblock \emph{PLOS Biology}, 17\penalty0 (6):\penalty0 e3000333, 2019.
\newblock \doi{10.1371/journal.pbio.3000333}.

\bibitem[Trisovic et~al.(2022)Trisovic, Lau, Pasquier, and
  Crosas]{Trisovic2022}
Ana Trisovic, Matthew~K. Lau, Thomas Pasquier, and Mercè Crosas.
\newblock {A large-scale study on research code quality and execution}.
\newblock \emph{Scientific Data}, 9\penalty0 (1), 2022.
\newblock \doi{10.1038/s41597-022-01143-6}.

\bibitem[Panadeiro et~al.(2021)Panadeiro, Rodriguez, Henry, Wlodkowic, and
  Andersson]{Panadeiro2021}
Veronica Panadeiro, Alvaro Rodriguez, Jason Henry, Donald Wlodkowic, and Magnus
  Andersson.
\newblock {A review of 28 free animal-tracking software applications: current
  features and limitations}.
\newblock \emph{Lab Animal}, 50\penalty0 (9):\penalty0 246–254, 2021.
\newblock \doi{10.1038/s41684-021-00811-1}.

\bibitem[Wilson et~al.(2014)Wilson, Aruliah, Brown, Chue~Hong, Davis, Guy,
  Haddock, Huff, Mitchell, Plumbley, Waugh, White, and Wilson]{Wilson2014}
Greg Wilson, D.~A. Aruliah, C.~Titus Brown, Neil~P. Chue~Hong, Matt Davis,
  Richard~T. Guy, Steven H.~D. Haddock, Kathryn~D. Huff, Ian~M. Mitchell,
  Mark~D. Plumbley, Ben Waugh, Ethan~P. White, and Paul Wilson.
\newblock {Best Practices for Scientific Computing}.
\newblock \emph{PLoS Biology}, 12\penalty0 (1):\penalty0 e1001745, 2014.
\newblock \doi{10.1371/journal.pbio.1001745}.

\bibitem[{Bioconda Team} et~al.(2018){Bioconda Team}, Grüning, Dale, Sjödin,
  Chapman, Rowe, Tomkins-Tinch, Valieris, and Köster]{Gruning2018}
{Bioconda Team}, Björn Grüning, Ryan Dale, Andreas Sjödin, Brad~A. Chapman,
  Jillian Rowe, Christopher~H. Tomkins-Tinch, Renan Valieris, and Johannes
  Köster.
\newblock {Bioconda: sustainable and comprehensive software distribution for
  the life sciences}.
\newblock \emph{Nature Methods}, 15\penalty0 (7):\penalty0 475–476, 2018.
\newblock \doi{10.1038/s41592-018-0046-7}.

\bibitem[Chen et~al.(2021)Chen, Tworek, Jun, Yuan, Pinto, Kaplan, Edwards,
  Burda, Joseph, Brockman, Ray, Puri, Krueger, Petrov, Khlaaf, Sastry, Mishkin,
  Chan, Gray, Ryder, Pavlov, Power, Kaiser, Bavarian, Winter, Tillet, Such,
  Cummings, Plappert, Chantzis, Barnes, Herbert-Voss, Guss, Nichol, Paino,
  Tezak, Tang, Babuschkin, Balaji, Jain, Saunders, Hesse, Carr, Leike, Achiam,
  Misra, Morikawa, Radford, Knight, Brundage, Murati, Mayer, Welinder, McGrew,
  Amodei, McCandlish, Sutskever, and Zaremba]{Chen2021}
Mark Chen, Jerry Tworek, Heewoo Jun, Qiming Yuan, Henrique Ponde de~Oliveira
  Pinto, Jared Kaplan, Harri Edwards, Yuri Burda, Nicholas Joseph, Greg
  Brockman, Alex Ray, Raul Puri, Gretchen Krueger, Michael Petrov, Heidy
  Khlaaf, Girish Sastry, Pamela Mishkin, Brooke Chan, Scott Gray, Nick Ryder,
  Mikhail Pavlov, Alethea Power, Lukasz Kaiser, Mohammad Bavarian, Clemens
  Winter, Philippe Tillet, Felipe~Petroski Such, Dave Cummings, Matthias
  Plappert, Fotios Chantzis, Elizabeth Barnes, Ariel Herbert-Voss,
  William~Hebgen Guss, Alex Nichol, Alex Paino, Nikolas Tezak, Jie Tang, Igor
  Babuschkin, Suchir Balaji, Shantanu Jain, William Saunders, Christopher
  Hesse, Andrew~N. Carr, Jan Leike, Josh Achiam, Vedant Misra, Evan Morikawa,
  Alec Radford, Matthew Knight, Miles Brundage, Mira Murati, Katie Mayer, Peter
  Welinder, Bob McGrew, Dario Amodei, Sam McCandlish, Ilya Sutskever, and
  Wojciech Zaremba.
\newblock {Evaluating Large Language Models Trained on Code}, 2021.

\bibitem[Yang et~al.(2024)Yang, Jimenez, Wettig, Lieret, Yao, Narasimhan, and
  Press]{Yang2024}
John Yang, Carlos~E. Jimenez, Alexander Wettig, Kilian Lieret, Shunyu Yao,
  Karthik Narasimhan, and Ofir Press.
\newblock {SWE-agent: Agent-Computer Interfaces Enable Automated Software
  Engineering}, 2024.

\bibitem[Wang et~al.(2024)Wang, Li, Song, Xu, Tang, Zhuge, Pan, Song, Li,
  Singh, Tran, Li, Ma, Zheng, Qian, Shao, Muennighoff, Zhang, Hui, Lin,
  Brennan, Peng, Ji, and Neubig]{Wang2025}
Xingyao Wang, Boxuan Li, Yufan Song, Frank~F. Xu, Xiangru Tang, Mingchen Zhuge,
  Jiayi Pan, Yueqi Song, Bowen Li, Jaskirat Singh, Hoang~H. Tran, Fuqiang Li,
  Ren Ma, Mingzhang Zheng, Bill Qian, Yanjun Shao, Niklas Muennighoff, Yizhe
  Zhang, Binyuan Hui, Junyang Lin, Robert Brennan, Hao Peng, Heng Ji, and
  Graham Neubig.
\newblock {OpenHands: An Open Platform for AI Software Developers as Generalist
  Agents}, 2024.

\bibitem[Jimenez et~al.(2024)Jimenez, Yang, Wettig, Yao, Pei, Press, and
  Narasimhan]{Jimenez2024}
Carlos~E. Jimenez, John Yang, Alexander Wettig, Shunyu Yao, Kexin Pei, Ofir
  Press, and Karthik Narasimhan.
\newblock {{SWE}-bench: Can Language Models Resolve Real-World {GitHub}
  Issues?}
\newblock In \emph{The Twelfth International Conference on Learning
  Representations (ICLR)}, 2024.

\bibitem[Kwa et~al.(2025)Kwa, West, Becker, Deng, Garcia, Hasin, Jawhar,
  Kinniment, Rush, Von~Arx, Bloom, Broadley, Du, Goodrich, Jurkovic, Miles,
  Nix, Lin, Painter, Parikh, Rein, Sato, Wijk, Ziegler, Barnes, and
  Chan]{Kwa2025}
Thomas Kwa, Ben West, Joel Becker, Amy Deng, Katharyn Garcia, Max Hasin, Sami
  Jawhar, Megan Kinniment, Nate Rush, Sydney Von~Arx, Ryan Bloom, Thomas
  Broadley, Haoxing Du, Brian Goodrich, Nikola Jurkovic, Luke~Harold Miles,
  Seraphina Nix, Tao Lin, Chris Painter, Neev Parikh, David Rein, Lucas
  Jun~Koba Sato, Hjalmar Wijk, Daniel~M. Ziegler, Elizabeth Barnes, and
  Lawrence Chan.
\newblock {Measuring AI Ability to Complete Long Software Tasks}, 2025.

\bibitem[Eliseeva et~al.(2025)Eliseeva, Kovrigin, Kholkin, Bogomolov, and
  Zharov]{Eliseeva2025}
Aleksandra Eliseeva, Alexander Kovrigin, Ilia Kholkin, Egor Bogomolov, and
  Yaroslav Zharov.
\newblock {EnvBench: A Benchmark for Automated Environment Setup}, 2025.

\bibitem[Bouzenia and Pradel(2024)]{Bouzenia2025}
Islem Bouzenia and Michael Pradel.
\newblock {You Name It, I Run It: An LLM Agent to Execute Tests of Arbitrary
  Projects}.
\newblock \emph{arXiv preprint arXiv:2412.10133}, 2024.
\newblock \doi{10.48550/ARXIV.2412.10133}.

\bibitem[Boiko et~al.(2023)Boiko, MacKnight, Kline, and Gomes]{Boiko2023}
Daniil~A. Boiko, Robert MacKnight, Ben Kline, and Gabe Gomes.
\newblock {Autonomous chemical research with large language models}.
\newblock \emph{Nature}, 624\penalty0 (7992):\penalty0 570–578, 2023.
\newblock \doi{10.1038/s41586-023-06792-0}.

\bibitem[Swanson et~al.(2025)Swanson, Wu, Bulaong, Pak, and Zou]{Swanson2025}
Kyle Swanson, Wesley Wu, Nash~L. Bulaong, John~E. Pak, and James Zou.
\newblock {The Virtual Lab of AI agents designs new SARS-CoV-2 nanobodies}.
\newblock \emph{Nature}, 646\penalty0 (8085):\penalty0 716–723, 2025.
\newblock \doi{10.1038/s41586-025-09442-9}.

\bibitem[Miao et~al.(2025)Miao, Davis, Zhang, Pritchard, and Zou]{Miao2025}
Jiacheng Miao, Joe~R. Davis, Yaohui Zhang, Jonathan~K. Pritchard, and James
  Zou.
\newblock {Paper2Agent: Reimagining Research Papers As Interactive and Reliable
  AI Agents}, 2025.

\bibitem[Gao et~al.(2025)Gao, Zhu, Sui, Kong, Aldogom, Huang, Noori, Shamji,
  Parvataneni, Tsiligkaridis, and Zitnik]{Gao2025}
Shanghua Gao, Richard Zhu, Pengwei Sui, Zhenglun Kong, Sufian Aldogom, Yepeng
  Huang, Ayush Noori, Reza Shamji, Krishna Parvataneni, Theodoros
  Tsiligkaridis, and Marinka Zitnik.
\newblock {ToolUniverse: An open platform for democratizing AI scientists},
  2025.

\bibitem[Ko et~al.(2011)Ko, Abraham, Beckwith, Blackwell, Burnett, Erwig,
  Scaffidi, Lawrance, Lieberman, Myers, Rosson, Rothermel, Shaw, and
  Wiedenbeck]{Ko2011}
Amy~J. Ko, Robin Abraham, Laura Beckwith, Alan Blackwell, Margaret Burnett,
  Martin Erwig, Chris Scaffidi, Joseph Lawrance, Henry Lieberman, Brad Myers,
  Mary~Beth Rosson, Gregg Rothermel, Mary Shaw, and Susan Wiedenbeck.
\newblock {The state of the art in end-user software engineering}.
\newblock \emph{ACM Computing Surveys}, 43\penalty0 (3):\penalty0 1–44, 2011.
\newblock \doi{10.1145/1922649.1922658}.

\bibitem[Shirky(2004)]{Shirky2004}
Clay Shirky.
\newblock {Situated Software}.
\newblock Essay, 2004.
\newblock URL \url{https://shirky.com/writings/situated_software.html}.

\bibitem[Litt et~al.(2025)Litt, Horowitz, van Hardenberg, and
  Matthews]{Litt2025}
Geoffrey Litt, Josh Horowitz, Peter van Hardenberg, and Todd Matthews.
\newblock {Malleable software: Restoring user agency in a world of locked-down
  apps}.
\newblock Ink \& Switch essay, 2025.
\newblock URL \url{https://www.inkandswitch.com/essay/malleable-software/}.

\bibitem[Pedersen et~al.(2020)Pedersen, Haurum, Hein~Bengtson, and
  Moeslund]{Pedersen2020}
Malte Pedersen, Joakim~Bruslund Haurum, Stefan Hein~Bengtson, and Thomas~B.
  Moeslund.
\newblock {3D-ZeF: A 3D Zebrafish Tracking Benchmark Dataset}.
\newblock In \emph{2020 IEEE/CVF Conference on Computer Vision and Pattern
  Recognition (CVPR)}, page 2423–2433. IEEE, 2020.
\newblock \doi{10.1109/cvpr42600.2020.00250}.

\bibitem[Aharon et~al.(2022)Aharon, Orfaig, and Bobrovsky]{Aharon2022}
Nir Aharon, Roy Orfaig, and Ben-Zion Bobrovsky.
\newblock {BoT-SORT: Robust Associations Multi-Pedestrian Tracking}, 2022.

\bibitem[{Anthropic}(2026)]{Anthropic2026}
{Anthropic}.
\newblock {Claude Code with Claude Opus 5.5}, 2026.
\newblock URL \url{https://claude.com/claude-code}.
\newblock Coding agent used for software development, November--December 2026.

\bibitem[Watanabe et~al.(2025)Watanabe, Li, Kashiwa, Reid, Iida, and
  Hassan]{Watanabe2025}
Miku Watanabe, Hao Li, Yutaro Kashiwa, Brittany Reid, Hajimu Iida, and Ahmed~E.
  Hassan.
\newblock {On the Use of Agentic Coding: An Empirical Study of Pull Requests on
  GitHub}, 2025.

\bibitem[Perry et~al.(2023)Perry, Srivastava, Kumar, and Boneh]{Perry2023}
Neil Perry, Megha Srivastava, Deepak Kumar, and Dan Boneh.
\newblock {Do Users Write More Insecure Code with AI Assistants?}
\newblock In \emph{Proceedings of the 2023 ACM SIGSAC Conference on Computer
  and Communications Security}, CCS ’23, page 2785–2799. ACM, 2023.
\newblock \doi{10.1145/3576915.3623157}.

\bibitem[Bridgeford et~al.(2026)Bridgeford, Campbell, Chen, Lin, Ritz,
  Vandekerckhove, and Poldrack]{Bridgeford2026}
Eric~W. Bridgeford, Iain~Declan Campbell, Zijiao Chen, Zhicheng Lin, Harrison
  Ritz, Joachim Vandekerckhove, and Russell~A. Poldrack.
\newblock {Twelve quick tips for AI-assisted coding in science}.
\newblock \emph{PLOS Computational Biology}, 22\penalty0 (7):\penalty0
  e1014428, 2026.
\newblock \doi{10.1371/journal.pcbi.1014428}.

\bibitem[Becker et~al.(2025)Becker, Rush, Barnes, and Rein]{Becker2025}
Joel Becker, Nate Rush, Elizabeth Barnes, and David Rein.
\newblock {Measuring the Impact of Early-2025 AI on Experienced Open-Source
  Developer Productivity}, 2025.

\bibitem[Spracklen et~al.(2024)Spracklen, Wijewickrama, Sakib, Maiti,
  Viswanath, and Jadliwala]{Spracklen2025}
Joseph Spracklen, Raveen Wijewickrama, A~H M~Nazmus Sakib, Anindya Maiti, Bimal
  Viswanath, and Murtuza Jadliwala.
\newblock {We Have a Package for You! A Comprehensive Analysis of Package
  Hallucinations by Code Generating LLMs}, 2024.

\bibitem[Koren et~al.(2026)Koren, Békés, Hinz, and Lohmann]{Koren2026}
Miklós Koren, Gábor Békés, Julian Hinz, and Aaron Lohmann.
\newblock {Vibe Coding Kills Open Source}, 2026.

\bibitem[Kalman(1960)]{Kalman1960}
R.~E. Kalman.
\newblock {A New Approach to Linear Filtering and Prediction Problems}.
\newblock \emph{Journal of Basic Engineering}, 82\penalty0 (1):\penalty0
  35–45, 1960.
\newblock \doi{10.1115/1.3662552}.

\bibitem[Kuhn(1955)]{Kuhn1955}
H.~W. Kuhn.
\newblock {The Hungarian method for the assignment problem}.
\newblock \emph{Naval Research Logistics Quarterly}, 2\penalty0 (1-2):\penalty0
  83–97, 1955.
\newblock \doi{10.1002/nav.3800020109}.

\bibitem[Bernardin and Stiefelhagen(2008)]{Bernardin2008}
Keni Bernardin and Rainer Stiefelhagen.
\newblock {Evaluating Multiple Object Tracking Performance: The CLEAR MOT
  Metrics}.
\newblock \emph{EURASIP Journal on Image and Video Processing}, 2008:\penalty0
  1–10, 2008.
\newblock \doi{10.1155/2008/246309}.

\bibitem[Ristani et~al.(2016)Ristani, Solera, Zou, Cucchiara, and
  Tomasi]{Ristani2016}
Ergys Ristani, Francesco Solera, Roger Zou, Rita Cucchiara, and Carlo Tomasi.
\newblock \emph{{Performance Measures and a Data Set for Multi-target,
  Multi-camera Tracking}}, page 17–35.
\newblock Springer International Publishing, 2016.
\newblock \doi{10.1007/978-3-319-48881-3_2}.

\bibitem[Luiten et~al.(2020)Luiten, Ošep, Dendorfer, Torr, Geiger,
  Leal-Taixé, and Leibe]{Luiten2021}
Jonathon Luiten, Aljoša Ošep, Patrick Dendorfer, Philip Torr, Andreas Geiger,
  Laura Leal-Taixé, and Bastian Leibe.
\newblock {HOTA: A Higher Order Metric for Evaluating Multi-object Tracking}.
\newblock \emph{International Journal of Computer Vision}, 129\penalty0
  (2):\penalty0 548–578, 2020.
\newblock \doi{10.1007/s11263-020-01375-2}.

\bibitem[Jocher and Qiu(2024)]{Jocher2024}
Glenn Jocher and Jing Qiu.
\newblock {Ultralytics {YOLO11}}.
\newblock \url{https://github.com/ultralytics/ultralytics}, 2024.
\newblock Software, version 11.0.0.

\bibitem[Zivkovic(2004)]{Zivkovic2004}
Z.~Zivkovic.
\newblock {Improved adaptive Gaussian mixture model for background
  subtraction}.
\newblock In \emph{Proceedings of the 17th International Conference on Pattern
  Recognition, 2004. ICPR 2004.}, page 28–31 Vol.2. IEEE, 2004.
\newblock \doi{10.1109/icpr.2004.1333992}.

\bibitem[Olson(2011)]{Olson2011}
Edwin Olson.
\newblock {AprilTag: A robust and flexible visual fiducial system}.
\newblock In \emph{2011 IEEE International Conference on Robotics and
  Automation}, page 3400–3407. IEEE, 2011.
\newblock \doi{10.1109/icra.2011.5979561}.

\bibitem[Garrido-Jurado et~al.(2014)Garrido-Jurado, Muñoz-Salinas,
  Madrid-Cuevas, and Marín-Jiménez]{GarridoJurado2014}
S.~Garrido-Jurado, R.~Muñoz-Salinas, F.J. Madrid-Cuevas, and M.J.
  Marín-Jiménez.
\newblock {Automatic generation and detection of highly reliable fiducial
  markers under occlusion}.
\newblock \emph{Pattern Recognition}, 47\penalty0 (6):\penalty0 2280–2292,
  2014.
\newblock \doi{10.1016/j.patcog.2014.01.005}.

\bibitem[Ge et~al.(2021)Ge, Liu, Wang, Li, and Sun]{Ge2021}
Zheng Ge, Songtao Liu, Feng Wang, Zeming Li, and Jian Sun.
\newblock {YOLOX: Exceeding YOLO Series in 2021}, 2021.

\bibitem[Jonker and Volgenant(1987)]{Jonker1987}
R.~Jonker and A.~Volgenant.
\newblock {A shortest augmenting path algorithm for dense and sparse linear
  assignment problems}.
\newblock \emph{Computing}, 38\penalty0 (4):\penalty0 325–340, 1987.
\newblock \doi{10.1007/bf02278710}.

\bibitem[Shi and Tomasi(1994)]{Shi1994}
Jianbo Shi and Carlo Tomasi.
\newblock {Good features to track}.
\newblock In \emph{Proceedings of the IEEE Conference on Computer Vision and
  Pattern Recognition}, pages 593--600, 1994.
\newblock \doi{10.1109/CVPR.1994.323794}.

\bibitem[Lucas and Kanade(1981)]{Lucas1981}
Bruce~D. Lucas and Takeo Kanade.
\newblock {An iterative image registration technique with an application to
  stereo vision}.
\newblock In \emph{Proceedings of the 7th International Joint Conference on
  Artificial Intelligence}, pages 674--679, 1981.

\bibitem[Fischler and Bolles(1981)]{Fischler1981}
Martin~A. Fischler and Robert~C. Bolles.
\newblock {Random sample consensus: a paradigm for model fitting with
  applications to image analysis and automated cartography}.
\newblock \emph{Communications of the ACM}, 24\penalty0 (6):\penalty0 381--395,
  1981.
\newblock \doi{10.1145/358669.358692}.

\bibitem[Umeyama(1991)]{Umeyama1991}
Shinji Umeyama.
\newblock {Least-squares estimation of transformation parameters between two
  point patterns}.
\newblock \emph{IEEE Transactions on Pattern Analysis and Machine
  Intelligence}, 13\penalty0 (4):\penalty0 376--380, 1991.
\newblock \doi{10.1109/34.88573}.

\end{thebibliography}
\clearpage
\appendix

\section{Supplementary material: detailed
methods}\label{supplementary-material-detailed-methods}

These sections give the details and default parameters of the methods
summarised in the main text.

\subsection{S1. Software and build}\label{s1.-software-and-build}

SwisTrack 4.3 is written in C++17 and uses OpenCV 4 or 5 for image
processing and wxWidgets 3 for the graphical interface; deep-learning
detectors and identity networks are run with OpenCV's dnn module. It is
built with CMake on Linux, macOS and Windows; continuous integration
builds it and runs all unit and end-to-end tests on Ubuntu 22.04 and
24.04, macOS (arm64 and x86-64) and Windows (Microsoft Visual C++ with
vcpkg). SwisTrack is free software under the GNU General Public License
version 3. Background subtraction can use a fixed background image or an
adaptive Gaussian-mixture model \citep{Zivkovic2004}; fiducial markers
are detected with OpenCV's ArUco module, which also supports AprilTag
families \citep{Olson2011, GarridoJurado2014}; deep-learning detectors
such as YOLOX \citep{Ge2021} and YOLO11 \citep{Jocher2024} are read in
the ONNX format.

\subsection{S2. Multi-object tracking}\label{s2.-multi-object-tracking}

Each track has a constant-velocity Kalman filter \citep{Kalman1960} with
position and velocity as its state, white-acceleration process noise
(default standard deviation 1 px per frame squared) and position
measurement noise (default 2 px). In each frame, detections are assigned
to tracks by optimal assignment \citep{Kuhn1955, Jonker1987} in four
stages, following ByteTrack \citep{Zhang2022} and OC-SORT
\citep{Cao2023}: confirmed tracks with detections of high confidence
(score at least 0.5); tracks that were tracked in the previous frame
with the remaining detections of low confidence (0.1 to 0.5); remaining
confirmed tracks with remaining high-confidence detections, using the
distance to the track's last observation instead of its prediction
(observation-centric recovery); and tentative tracks with the remaining
high-confidence detections. The cost of an association is the squared
Mahalanobis distance of the detection to the track's prediction, divided
by the gate (the 99.9\% quantile of the chi-square distribution, 13.8 in
two dimensions); associations outside this gate or farther than a
maximum distance are not allowed. A direction term, weighted 0.2 by
default, adds the angle between the track's recent direction of motion
and the direction to the detection, divided by π (observation-centric
momentum \citep{Cao2023}). After an occlusion, the filter is re-run
along a virtual trajectory between the last observation and the new one
(observation-centric re-update). Unmatched detections with a score of at
least 0.6 start tentative tracks, which are confirmed after three
associated detections; confirmed tracks that are not associated are lost
and deleted after 30 frames. When the number of objects N is known, only
N identities are used: a newly confirmed track takes a free identity or
the identity of the lost track whose last observation is closest
(optimal assignment), and spurious tracks are dropped. All parameters
and their defaults are documented in the component's description
(SwisTrackEnvironment/Components/MultiObjectTracking.xml).

\subsection{S3. Camera-motion
compensation}\label{s3.-camera-motion-compensation}

With a moving camera, the motion of the background between consecutive
frames is estimated and removed from the tracks, as in BoT-SORT
\citep{Aharon2022}. The previous frame is converted to grey and scaled
to a width of at most 960 px. Up to 400 corners (minimum eigenvalue of
the structure tensor \citep{Shi1994}, at least 8 px apart and at least
1\% of the strongest response) are selected outside the boxes of the
detected animals, or in the whole frame if fewer than 40 remain, and
followed into the current frame with pyramidal Lucas-Kanade optical flow
\citep{Lucas1981} (21 × 21 px window, three levels). A similarity
transform (translation, rotation and uniform scale) is fitted to the
matched corners by RANSAC \citep{Fischler1981} (200 random pairs,
inliers within 3 px at full resolution) and refined twice by least
squares on the inliers \citep{Umeyama1991}; it is used if at least 20
corners are inliers. Each track's state (position and velocity),
covariance, last observations and filtered log size are transformed with
it before prediction. The option (CompensateCameraMotion) is off by
default.

\subsection{S4. Blob splitting}\label{s4.-blob-splitting}

The area of a single object is learned as the running median of the blob
areas, as most blobs are single objects. A blob whose area is at least
1.6 times the object area is split into k = round(area / object area)
detections (at least 2 and at most 4 by default). The pixels of the blob
are fitted by expectation maximisation with k Gaussians of the shape of
a single object, starting from k-means clustering and from positions
along the blob's major axis; the best fit gives the positions and
orientations of the k objects. Split detections receive a lower
confidence (0.55), so that they can continue tracks but not start new
ones.

\subsection{S5. Apparent-size cue}\label{s5.-apparent-size-cue}

With a camera above the arena, an animal closer to the camera appears
larger, and individuals differ in size. Each track therefore filters the
logarithm of its apparent size (the square root of the blob area) with a
scalar Kalman filter (random walk with a relative change of 0.01 per
frame; relative measurement noise 0.15). Only blobs that were not split
update the size. The squared normalised difference between a detection's
size and the track's filtered size, capped at 9 (three standard
deviations) and divided by 9, is added to the association cost with a
weight w (0.5 in our experiments), so that a size mismatch makes an
association less likely, but never impossible. The same term is used
when re-identifying lost tracks. Each track also reports a relative
height, 1 − exp(s\_min − s), from its filtered log size s and the
smallest log size s\_min observed for it.

\subsection{S6. Multi-camera 3D
tracking}\label{s6.-multi-camera-3d-tracking}

Cameras are described by a pinhole model with OpenCV lens distortion;
their poses are estimated from at least four reference points with known
world coordinates (solvePnP, with the IPPE method for planar
references). Each detection defines a viewing ray. In each frame, the
predicted 3D position of each track first claims the nearest ray in each
view (guided matching); the remaining detections are paired across views
by optimal assignment of the distances between their rays, accepting
pairs whose rays pass within a maximum gap. Matched rays are intersected
by least squares, and points outside the tracking volume are rejected. A
track seen in only one view is updated with the point on that ray
closest to its prediction. The 3D positions are tracked with the
multi-object tracker in three dimensions (gate 16.3, the 99.9\%
chi-square quantile in three dimensions).

\subsection{S7. Identity recovery and identity
network}\label{s7.-identity-recovery-and-identity-network}

Tracks closer than 40 px are in an encounter; encounters of the same
tracks separated by at most 5 frames are merged. Appearance features
(log area, length, width and intensity statistics of the blob) are
collected only from tracks that are alone and whose blob was not split.
Each identity's model is the running mean and scatter of its features,
normalised by the spread of all samples. When an encounter ends, the
features of each involved track over the next 120 frames (2 s at 60
frames per second), or until the next encounter, are compared with the
models of the identities that entered it. The cost of track i carrying
identity k is the Mahalanobis distance of the track's mean features to
the model of identity k, using the pooled covariance of the involved
identities plus 0.05 times the identity matrix. The optimal permutation
of identities, with a penalty of 3 for each changed identity, is
accepted if it reduces the cost by more than 5 and to less than half of
the cost of keeping the identities. Encounters are decided in
chronological order. Offline (\texttt{swistrack-reid}), the correction
applies from the end of the encounter; live, from the frame of the
decision.

\texttt{train\_identity.py} trains a network from a SwisTrack run. Crops
of 1.4 times the median animal length (aspect ratio 3:1) are cut around
animals that are alone, rotated to the animal's major axis and its
direction of motion, and normalised to zero mean and unit variance. The
network has four blocks of 3 × 3 convolution (16 to 64 channels), batch
normalisation, ReLU and max pooling, followed by global average pooling,
dropout (0.3) and a linear layer with one output per animal. It is
trained with AdamW, a one-cycle learning rate schedule (maximum 3 ×
10\textsuperscript{-3}), label smoothing (0.1) and augmentation
(mirroring across the body axis, rotation, shift, contrast), for at most
2,000 steps of 64 crops. The initial labels are the tracks in the
longest run of frames (at least 10) in which all N animals are alone.
Further runs are labelled by optimal assignment of the tracks' mean
class probabilities and accepted if the mean probability exceeds 0.5 and
the minimum 0.2; the network is retrained after each round (at most 5).
A self-check measures the fraction of the remaining runs in which the
network names N different animals; the network is used only if this
fraction is at least 0.8. The network is exported to ONNX and run with
OpenCV.

\subsection{S8. Contrastive identity
learning}\label{s8.-contrastive-identity-learning}

\texttt{contrastive\_identity.py} uses the crops of animals that are
alone (no other track within one body length, blob not split) of a
SwisTrack run, cut and rotated as for the identity network (S7) and
scaled up to a height of at least 32 px for small animals. Tracklets are
runs of consecutive frames in which a track is alone; tracklets of at
least three frames are used for training. The network has the
convolutional blocks of the identity network, followed by global average
pooling, a linear layer with 16 outputs and normalisation to unit
length. In each of 3,000 steps (AdamW, one-cycle learning rate schedule
with a maximum of 3 × 10\textsuperscript{-3}, the augmentation of S7),
it draws random frames, and in each up to 16 of the tracklets alone in
it, with two random crops of each, until the batch holds at least 256
crops. Each crop must identify the other crop of its tracklet among all
crops of its frame (InfoNCE loss on cosine similarities with temperature
0.1); crops of different frames are not compared, as they may show the
same animal. The mean embeddings of the tracklets, normalised to unit
length, are clustered into N clusters by k-means (weighted by tracklet
length), started from the tracklets alone in the frame with the most of
them (certainly different animals) and, if these are fewer than N, from
the longer tracklets farthest from all centres. Self-check: over all
frames, the fraction of pairs of training tracklets alone in the same
frame that fall into the same cluster, multiplied by N (1 for random
clusters, 0 if the clusters separate the animals). If it is below 0.05,
identities are assigned globally. Each crop has a log-likelihood for
each identity equal to minus its squared distance to the identity's
centre divided by 2.5; each tracklet sums these over its crops, and
stands for its track up to the frame, in the gaps before and after it,
in which the track came closest to another track (where the tracker most
likely swapped animals). Along each track, a forward-backward pass
smooths these scores, with a probability of 10\textsuperscript{-3} that
the track changes animal between two consecutive tracklets. In order of
decreasing margin between their best and second-best identity, tracklets
take the best identity that no overlapping tracklet has taken; tracklets
left over then take the best identity that no other tracklet has during
their own frames, and where two tracklets of one identity overlap, each
frame goes to the one nearer in time. The identities' centres are then
recomputed as the mean embedding of the crops assigned to them, and the
assignment repeated three times, which corrects clusters that had mixed
up two similar animals. Otherwise, the embedding is written as the
appearance of the particles, and \texttt{swistrack-reid} corrects the
identities with its default settings. In development, the within-frame
loss and the clustering started from one frame raised the fraction of
tracklets assigned to the right animal on zebrafish\_80\_3 from 69\%
(pairs of crops, k-means with random starts) to 99.3\%. A first version
of this tool used pairs of crops (a contrastive loss with margin 1),
random starts and no smoothing; the change probability and the
refinement were set after the version without refinement introduced
identity switches on drosophila\_59. The placement of identity changes
at the closest approach (instead of halfway through the gap) and the
assignment of left-over tracklets were chosen on all 31 videos with
three random seeds each (mean IDF1 98.8\% to 99.0\%), although they
lowered mice\_2\_2 from 90.3\% to 89.3\%; placing changes at the closest
approach only in short gaps, or in the middle of a long contact, did not
help.

\subsection{S9. Benchmark settings}\label{s9.-benchmark-settings}

Synthetic videos were generated with \texttt{swistrack-synth} (scenarios
fish, crowded, occlusion, fast and noise; 600 frames; seeds 1--3) and
scored with a 10 px threshold. 3D-ZeF \citep{Pedersen2020}: the four
training sequences (the test sequences have no public ground truth), at
half resolution (1352 × 760 px); ground truth at the centres of the
annotated bounding boxes in the top view, scored with a 40 px threshold
(about half a fish length), and 3D tracks scored at 3 cm. SwisTrack:
background subtraction from a median background, threshold 40, minimum
blob area 60 px, blob splitting, multi-object tracking with the known
number of fish and a maximum distance of 70 px, size weight 0.5 where
used; 3D: \texttt{swistrack-3d} with a maximum ray gap of 2 cm,
measurement noise 2 cm, process noise 0.05 cm per frame squared and a
maximum distance of 5 cm. idTracker \citep{PerezEscudero2014}: Beta
branch (commit ca308d1) run under GNU Octave 11.3 with the changes
listed in benchmark/3dzef/idtracker2014. idtracker.ai 6.0.14
\citep{Torrents2026}: the same segmentation (background subtraction,
intensity threshold 40, area at least 60 px). Times were measured on an
Apple M4 Pro laptop (48 GB) without other load.

idtracker.ai benchmark \citep{Torrents2026}: the 31 videos whose ground
truth is in the benchmark's public repository (29 of the 33 videos of
the benchmark, and zebrafish\_2 and zebrafish\_8, which are not part of
it and are not shown in Figure 5); the first 1.2 GB of each video was
downloaded and its first 3,600 frames or fewer were tracked
(benchmark/idtrackerai). SwisTrack used the segmentation parameters,
arena and body length that the benchmark provides for each video, and
the candidate segmentation whose blob count was closest to the number of
animals; multi-object tracking with the known number of animals, a
maximum distance of one body length and size weight 0.5. Contrastive
identity learning (S8) was applied to the output of motion tracking; for
comparison, identities were also corrected with identity recovery
(\texttt{swistrack-reid}), with the identity network
(\texttt{train\_identity.py}) where it could be trained and passed its
self-check. IDF1 was computed over all frames, including crossings, at a
match distance of one body length, as in \citet{Torrents2026}, whose
published medians (IDF1 with crossings, tracking time; Figure 1---source
data 1 of that article) were used for idtracker.ai 6 and TRex 1.1.9.
SwisTrack's tracking time is the fastest of three runs, as the laptop
was not always idle; the time of contrastive identity learning (training
and assignment), the fastest of three runs with random seeds 0, 1 and 2,
is added. IDF1 is that of seed 0 (the default); the range over the three
seeds is given in benchmark/idtrackerai. zebrafish\_2 and zebrafish\_8
reached IDF1 99.95\% and 91.9\%. Held-out test: with the code frozen at
commit 4b4842a, the same pipeline was run on a segment from the middle
of each video, which was not used in development
(\texttt{fetch\_segment.py}, which reads the video's AVI index and
downloads with HTTP range requests the same number of bytes as for the
first segment, from the first keyframe after the midpoint;
\texttt{prepare.py\ -\/-segment}). The segments started at frames
4,511--18,396 and were as long as the first ones (1,036--3,599 frames).
On the 29 videos, the median IDF1 was 99.84\% for flies, 99.75\% for
mice and 99.92\% for zebrafish (first segments: 99.94\%, 99.09\% and
99.92\%), 25 videos reached 99\% or more, and the IDF1 was at least that
of idtracker.ai 5's output on the same frames (from the benchmark's
tracked sessions) on 25 videos. Contrastive identity learning lowered
the IDF1 below that of motion tracking on drosophila\_59 (99.98\% to
97.07\%; seeds 95.96--97.07\%) and drosophila\_72 (99.94\% to 99.19\%),
although its self-check passed; on drosophila\_59, the clustering gave
five flies two identities each (one early, one late) and five flies
none. The lowest values were 95.2\% (drosophila\_38), 97.1\%
(drosophila\_59), 97.5\% (zebrafish\_10\_3, where a swap of three fish
at a crossing was kept) and 98.8\% (mice\_2\_2, 89.3\% on the first
segment). Results were identical for the three seeds on 19 videos and
differed by up to 2.0 percentage points (zebrafish\_10\_3). AnimalTrack
\citep{Zhang2023AT}: a COCO-pretrained YOLO11s \citep{Jocher2024} was
fine-tuned for 30 epochs (one class, every third frame of 28 training
videos, 640 px input); four training videos (chicken\_5, horse\_4,
pig\_4, rabbit\_3) were held out to tune SwisTrack's tracker (maximum
distance 100 px, Euclidean gating, high-confidence threshold 0.6,
measurement noise 20 px, three detections to confirm a track). ByteTrack
and BoT-SORT were run with Ultralytics 8.4 and its default tracker
settings, with the same detector and confidence threshold (0.1). Boxes
were matched at IoU ≥ 0.5. Worked example: deer\_1 (test), with the
settings above; the other deer videos were deer\_2 and deer\_3 (test)
and deer\_4 to deer\_7 (training videos, used for the detector but not
for tuning the tracker). Camera motion in Figure 6b was estimated
independently with OpenCV (similarity transform from Shi-Tomasi corners
and Lucas-Kanade flow at half resolution, RANSAC).

\end{document}